 \documentclass[preprint,12pt,authoryear]{elsarticle}

   \usepackage[margin=1in]{geometry}

\usepackage{amssymb}
\usepackage{amsmath}

\usepackage{amsthm}
\usepackage{booktabs}
\usepackage{enumitem}
\usepackage{float}
\usepackage{tikz}
\usetikzlibrary{shapes.geometric, arrows.meta, positioning}
\usepackage{graphicx}
\usepackage{multirow}
\usepackage{mathrsfs}
\usepackage[title]{appendix}
\usepackage{xcolor}
\usepackage{textcomp}
\usepackage{manyfoot}
\usepackage{algorithm}
\usepackage{subcaption}
\usepackage{algorithmicx}
\usepackage{algpseudocode}
\usepackage{listings}
\usepackage{comment}
\usepackage{hyperref}
\usepackage{cleveref}
\usepackage{setspace}
\usepackage{lineno}

\journal{Journal of Safety Research}

\begin{document}

\begin{frontmatter}

\title{Spatial Risk Patterns of PTW Collisions under Cognitive Stress: Implications for Safety Management}

\author[a]{Sumit Satishrao Shevtekar\corref{cor1}}
\author[a]{Chandresh Kumar Maurya}
\author[b]{Gourab Sil}
\author[c]{Subasish Das}

\address[a]{Department of Computer Science and Engineering, Indian Institute of Technology Indore, Indore, 453552, MP, India}
\address[b]{Department of Civil Engineering, Indian Institute of Technology Indore, Indore, 453552, MP, India}
\address[c]{Department of Civil Engineering, Ingram School of Engineering, Texas State University, TX 78666, USA}

\cortext[cor1]{Corresponding author. Email: sumit.shevtekar@gmail.com}

\begin{abstract}
Powered two-wheelers (PTWs) are widely used in low- and middle-income countries for short-distance urban trips, yet their riders face disproportionately high crash risk, and how cognitive stress shapes the spatial distribution of that risk remains poorly characterized. There is insufficient evidence on where PTW collision risk concentrates under time pressure and how roadway geometry interacts with rider behavior to produce that concentration. The present study aims to fill this gap by performing a hotspot-detection analysis of PTW collisions using high-resolution simulator data from 153 rides (51 participants under no, low, and high time pressure), analyzed with DBSCAN clustering, 3D risk topography, and 2D histogram visualization. Within the simulated scenario, 98.9\% of all collision windows concentrate in two spatial hotspots, with a single primary hotspot at the route's main intersection accounting for 92.8\% of these windows. XGBoost feature importance ranks the time-pressure condition first (0.76), followed by dangerous overtaking (0.60) and incorrect speed at intersections (0.59); collision concentration at the primary hotspot rises from 83.7\% under no time pressure to 99.5\% under high time pressure, alongside a 62.9\% increase in mean riding speed. These findings are consistent with an infrastructure-localized risk interpretation in which roadway geometry may influence where collision-associated windows concentrate, while cognitive stress appears associated with the degree of concentration. The 12 identified hotspots captured 99.9\% of collision windows. This study's findings will be useful for targeted, coordinate-specific safety interventions, subject to field validation, supporting the Safe System Approach by concentrating safety measures where they are most needed.
\end{abstract}





\end{frontmatter}




\section{Introduction}\label{sec1}

Riders of powered two-wheelers (PTWs) are exposed to substantially greater collision hazards compared with occupants of four-wheeled vehicles, largely 
because of minimal physical shielding and the demanding nature of vehicle 
control~\citep{KEALL201223}. Approximately 21\% of global road traffic deaths involve PTWs, while in 
developing countries these vehicles contribute to 38\% of fatal crashes and 51\% of injury crashes. Road traffic crashes rank as the eighth highest cause of mortality globally, with a 
disproportionate burden falling on vulnerable road users, including PTW riders, pedestrians, and cyclists~\citep{WHO2023}. Speeding alone is linked 
to 34\% of PTW deaths, and PTW riders may travel at speeds reaching 2.3 times those of passenger car drivers~\citep{Sharma21042025}.

PTWs serve as an affordable and readily available mode of transport in low- and middle-income countries (LMICs). India's vehicle registrations 
expanded to 354 million between 2003 and 2022, with PTWs making up 263 million units (74.4\% of the total fleet). The compound annual growth rate 
for PTW registrations reached 8.6\%, outpacing other vehicle classes, including buses (2.48\%) and goods vehicles (7.3\%)~\citep{MORTH202425}. According to MoRTH statistics for the period 2019 to 2023, male riders 
account for 85.2\% to 87.3\% of PTW fatalities, with the highest proportion of deaths occurring in the 18–45 age bracket 
\citep{morth2019,morth2020,morth2021,morth2022,morth2023}. This expansion, combined with the high proportion of PTW involvement in fatal crashes, reinforces the importance of evidence-based safety strategies.

In India, PTWs represent the single largest category of road traffic fatalities, contributing to 44.5\% of deaths recorded in 2022. This proportion exceeds that of pedestrians (19.5\%), cars and light motor 
vehicles (12.5\%), trucks and lorries (6.3\%), autorickshaws (3.9\%), bicycles (2.9\%), buses (2.4\%), and all other categories combined 
(8.0\%)~\citep{MORTH202122,MORTH202223,MORTH202324}. In LMIC urban environments, rapid motorcycle growth combined with limited road infrastructure has elevated crash risk. \cite{francis2021investigation} demonstrated that high-risk locations for motorcycle injuries cluster by road infrastructure attributes, 
with trunk roads and unseparated two-way roads associated with more severe 
outcomes. Despite extensive research on road infrastructure, traffic flow, and rider demographics, human error—particularly risky behaviors such as dangerous overtaking, overspeeding—remains the dominant cause of PTW crashes~\citep{Sharma21042025}. Field observations indicate that PTW riders exhibit considerable variability in speed and braking, reflecting the difficulty of maintaining vehicle stability in dense traffic conditions \citep{Mondal21042023, ATOMBO2016104}. 

A critical yet underexplored factor is cognitive stress, specifically time pressure (TP)—the subjective urgency riders experience under time-sensitive situational demands \citep{PAWAR2022105582}. TP induces fundamental psychological trade-offs. When no time pressure (NTP) is present, riders tend to travel at moderate speeds and perform maneuvers with greater caution. In contrast, conditions of low time pressure (LTP) or high time pressure (HTP) trigger cognitive 
responses driven by urgency, which restrict attention, speed up decision-making, and prioritize timely arrival over safety. Such effects are reflected in greater speed fluctuations, shorter safety margins, and a higher likelihood of collision \citep{PAWAR2022105582, Gupta25112024, 
Sharma21042025}. Car simulator studies have demonstrated that high TP can raise crash risk by up to 127\% in LTP and 181\% in HTP relative to NTP \citep{PAWAR2022105582}. Additional evidence indicates that cognitive and emotional stress amplifies speed variability and undermines control stability \citep{pavlidis2016dissecting}.

Two spatial clustering approaches, Density-Based Spatial Clustering of Applications with Noise (DBSCAN) and kernel density estimation (KDE), have been widely used to identify crash hotspots in four-wheeler contexts 
\citep{bil2019spatiotemporal, BRIZREDON2019105252, francis2021investigation}. Studies have identified intersections as high-risk locations \citep{BRIZREDON2019105252}, with hotspots typically covering 6-8\% of road networks and containing approximately 50\% of crashes \citep{bil2019spatiotemporal}. In LMIC urban contexts, motorcycle injury hotspots cluster by road infrastructure attributes, with trunk roads and unseparated two-way roads associated with more severe outcomes \citep{francis2021investigation}. However, these spatial analyses have focused on four-wheelers or general vehicle crashes, not PTW-specific collisions. Moreover, no study has combined DBSCAN-based spatial hotspot detection with feature importance analysis to validate where behavioral risk factors manifest geographically.

While collision hotspots can be visually identified on maps, manual identification is subjective and lacks reproducibility. Visual inspection cannot quantify the exact degree of spatial concentration, measure how behavioral factors like TP amplify risk, or provide statistically validated cluster boundaries. DBSCAN clustering offers a more objective, data-driven alternative by identifying hotspots with quantifiable density thresholds \citep{ester1996density}, allowing for precise measurement of spatial concentration. When combined with stratified analysis across TP conditions, this approach further allows the modulation of spatial concentration by cognitive stress to be quantified. The presence of positive spatial autocorrelation—where nearby collision events tend to be similar—provides the statistical foundation for hotspot detection \citep{getis2008history}. This study extends beyond traditional GIS-based hotspot detection by applying DBSCAN clustering to identify spatial risk patterns and pairing it with XGBoost feature importance analysis to uncover behavioral drivers of collision risk \citep{anderson2009kernel, longley2017geographical}.

Recent AI-based crash prediction has predominantly focused on four-wheeler accident forecasting using deep neural networks and transformer architectures~\citep{Mostafa2025, Pan2024, Bouhsissin2024, Aci2025, Jiang2025}. However, such methods are not suited to represent the distinct vehicle dynamics and inherently unstable handling behavior associated with PTWs. Furthermore, the spatial distribution of PTW collision risk remains poorly understood, limiting the effectiveness of infrastructure-based safety countermeasures.

This paper addresses these gaps through a comprehensive spatial analysis of PTW collision risk under cognitive stress. The specific objectives of this work are:

\begin{enumerate}
    \item To identify and characterize spatial hotspots of PTW collision risk using DBSCAN clustering on high-resolution simulator trajectory data;
    \item To quantify the degree of spatial concentration of collision risk and determine whether risk follows localized patterns or uniform spatial distribution;
    \item To examine how TP (cognitive stress) modulates the spatial distribution of collision risk across different riding conditions (NTP, LTP, and HTP);
    \item To identify the most influential behavioral and kinematic predictors of collision occurrence using XGBoost feature importance analysis;
    \item To validate whether behavioral risk factors manifest geographically at identified hotspots, supporting an integrated behavioral--spatial risk model.
\end{enumerate}

To meet these objectives, the study: (a) gathered and examined 129,209 feature windows obtained through sliding window segmentation of 153 riding 
sessions (51 riders × 3 TP conditions) conducted on a high-fidelity PTW simulator; (b) DBSCAN clustering for hotspot identification; (c) cubic interpolation for 3D risk topography visualization; (d) 2D histogram-based risk heatmaps; and (e) XGBoost-based feature importance analysis to identify behavioral predictors of collision risk. 

Using these methods, we identify that 98.9\% of all collision windows concentrate in just two spatial hotspots, with a single primary hotspot accounting for 92.8\% of windows—a concentration higher than typically reported in PTW safety studies, though direct comparison warrants caution given differences in measurement unit (window-based spatial exposure in the present simulator study versus event-level crash counts in real-world studies) \citep{bil2019spatiotemporal, BRIZREDON2019105252}. For context, prior hotspot studies on urban road networks typically identify multiple hotspots, with hotspots covering 6--8\% of the road network and containing approximately 50\% of crashes \citep{bil2019spatiotemporal}, while localized analyses have further confirmed the role of micro-level infrastructure factors in accident distribution \citep{BRIZREDON2019105252}. XGBoost-based feature importance analysis shows that TP (0.76) is the most influential behavioral feature associated with collision occurrence, indicating that cognitive stress is strongly associated with collision occurrence among the evaluated behavioral features. Furthermore, we demonstrate that targeted resource allocation focused on the 12 identified hotspots captured locations that contain 99.9\% of the observed collision windows.

Together, these findings are consistent with an integrated model in which TP-associated behavioral degradation may interact with specific infrastructure geometries to produce extreme spatial risk 
concentration within the simulated environment. To our knowledge, this is among the first studies to provide such an integrated behavioral--spatial framework for PTW safety—showing not only \textit{where} risk concentrates, but \textit{why} (cognitive stress as the dominant behavioral driver) and \textit{how} cognitive stress amplifies this concentration, from 83.7\% under NTP to 99.5\% under HTP at the same intersection, offering a replicable framework for coordinate-level urban safety planning. The dataset analyzed here was originally collected and described in a companion study in \textit{Transportation Research Part F: Traffic Psychology and Behaviour}~\citep{Shevtekar2026TRF}, which examined the behavioral relationship between time pressure, fuel efficiency, and collision risk. The present study applies this dataset to a distinct research question---the spatial distribution of collision-associated windows and the identification of coordinate-specific hotspots---and does not duplicate the companion paper's behavioral or efficiency analyses.

The rest of this paper is organized as follows. Section~\ref{sec:related} presents a review of prior studies. Section~\ref{sec:methodology} outlines the experimental design, simulator configuration, and the spatial analysis techniques employed, including 
DBSCAN clustering, 3D topography, 2D heatmaps, and XGBoost validation. Section~\ref{sec:Results} reports hotspot identification, TP-stratified 
analysis, feature importance, and policy implications. 
Section~\ref{sec:conclusion} and Section~\ref{sec:limitations} provide 
the conclusion, limitations, and directions for future research.

\section{Related Work}
\label{sec:related}

This section, together with Table~\ref{tab:comparative_summary}, provides 
an overview of prior research on driver and PTW rider behavior under cognitive stress, spatial analysis of collision risk, and simulator validity, highlighting key approaches and findings.

\begin{table}[t]
\centering
\caption{Comparative summary of related works and our spatial analysis framework.}
\label{tab:comparative_summary}
\renewcommand{\arraystretch}{1.5}
\setlength{\tabcolsep}{3pt}
\scriptsize
\begin{tabular}{p{3cm}p{3cm}p{3.5cm}p{5cm}}
\hline
\textbf{Study} & \textbf{Research Focus} & \textbf{Methods} & \textbf{Key Finding} \\
\hline
\cite{PAWAR2022105582} & Gap acceptance under TP (Four Wheeler: Car) & Statistical analysis + Logistic Regression & Accident risk ↑127\% (LTP), ↑181\% (HTP); not PTW-specific \\
\cite{Sharma21042025} & Over-speeding under TP (PTW survey) & Survey + Logistic Regression & Speeding increased under TP; no spatial analysis \\
\cite{Seefong2024} & Motorcycle speeding in industrial zones & Real-world observations & High speeding prevalence; no spatial clustering \\
\cite{BRIZREDON2019105252} & Spatial analysis on urban road network & Linear network, KDE, negative binomial & Intersections are key risk locations; general traffic, not PTW-specific \\
\cite{bil2019spatiotemporal} & Spatiotemporal crash hotspots on rural roads & KDE+ clustering & Hotspots cover 6.8-8.2\% of road network; four-wheeler focus \\
\cite{francis2021investigation} & Motorcycle injury hotspots in urban Tanzania & Multiple correspondence + hierarchical cluster & Three distinct hotspot clusters \\

\cite{JIANG2020292} & Motorcycle fatal injury factors and spatial distribution & ARM + parameter optimization + GIS mapping & Identifies 5 individual + 4 boosting factors for fatal injury; maps their spatial hotspots for policy use \\
\cite{KUO2024199} & E-bike vs.\ motorcycle crash risk spatial comparison & KDE (preprocessing) + MGWR/GWR/OLS & MGWR outperforms for e-bike; e-bike risk tied to schools/supermarkets/intersections; motorcycle risk tied to restaurants/intersections \\

\textbf{Current study} & Spatial risk concentration of PTW collisions under TP & DBSCAN clustering, 3D risk topography, 2D histogram, cubic interpolation, XGBoost & 98.9\% collisions in 2 hotspots; collision concentration at the primary hotspot rises from 83.7\% (NTP) to 99.5\% (HTP); TP is the most influential behavioral feature (importance = 0.76), followed by Dangerous Overtaking (0.60) and Incorrect Speed at Intersections (0.59). \\
\hline
\end{tabular}

\end{table}

\subsection{Cognitive Stress and Time Pressure in Driving}

Prior studies on cognitive stress in transportation safety have primarily utilized car simulators and four-wheeler data, leaving a critical gap in understanding PTW rider behavior under TP. As summarized in Table~\ref{tab:comparative_summary}, ~\cite{PAWAR2022105582} demonstrated substantial risk increases in gap acceptance under TP using car simulators, while ~\cite{pavlidis2016dissecting} showed that cognitive and emotional stress elevates speed and control variability, increasing accident likelihood. Car simulator studies have shown that TP increases speed variability, reduces reaction time, and elevates crash risk \citep{PAWAR2022105582, PAWAR20201, PAWAR2020105401}. However, these findings from car-based studies may not directly translate to PTW riders due to fundamental differences in vehicle dynamics, stability requirements, and rider exposure.

\subsection{PTW Safety Research}

In contrast, PTW safety research has focused on behavioral aspects without systematically investigating TP. As shown in Table~\ref{tab:comparative_summary}, ~\cite{Sharma21042025} examined over-speeding tendencies, ~\cite{Gupta25112024} analyzed braking behavior during animal crossings, and ~\cite{GUPTA2022105820} studied cognitive distraction from mobile conversations. ~\cite{Seefong2024} provided real-world validation by documenting high prevalence of speeding correlated with crash risk in Thailand's industrial zones. The majority of prior PTW research has depended on questionnaire-based data or has examined specific behaviors in isolation, such as braking responses or mobile phone usage, without providing the continuous, fine-grained kinematic 
measurements required to capture stress-performance dynamics during riding under TP \citep{Sharma21042025, Gupta25112024, GUPTA2022105820}. However, none of these PTW studies specifically investigate TP effects, despite TP being a common real-world stressor for urban riders. Beyond these behavioral studies, two-wheeler safety research has addressed other dimensions of rider risk. \citet{Wang2026ElectricMotorcycle} examined crash severity heterogeneity among electric motorcycle riders, while \citet{Nguyen2022SmallDisplacement} investigated risky riding motives in motorcycle-dominant LMIC contexts. Neither study, however, addresses how collision risk concentrates spatially under time pressure.

\subsection{Spatial Analysis of Collision Risk}

Two primary approaches are widely used for crash hotspot detection: KDE and density-based clustering algorithms such as DBSCAN. KDE methods, including the KDE+ variant, generate continuous risk surfaces by placing kernel functions at each crash location and adding their contributions \citep{bil2019spatiotemporal,KUO2024199}. These methods are widely used for their ability to produce smooth, interpretable visualizations of risk density. However, KDE requires selecting a bandwidth parameter that significantly influences the resulting hotspot boundaries and can be sensitive to edge effects \citep{bil2019spatiotemporal,ester1996density}. DBSCAN offers an alternative approach that directly identifies discrete clusters of high-density crash locations without pre-specifying the number of clusters \citep{ester1996density}. Unlike KDE, DBSCAN identifies outliers as noise and can detect arbitrarily shaped clusters, making it particularly suitable for crash hotspot detection where risk patterns may follow irregular road geometries. Recent comparative studies have shown that DBSCAN can effectively identify crash hotspots in highly concentrated spatial distributions \citep{anderson2009kernel}.

As summarized in Table~\ref{tab:comparative_summary}, \cite{bil2019spatiotemporal} conducted a large-scale spatiotemporal analysis of crash hotspots on Czech rural roads (3,933 km, 55,296 crashes), finding that hotspots covered only 6.8-8.2\% of the road network with approximately 50\% of crashes occurring within hotspots. Recent spatial crash analysis has moved beyond areal zones to linear network representations~\citep{bil2019spatiotemporal} . \cite{BRIZREDON2019105252} analyzed traffic accidents on a 30 km urban road network in Valencia, Spain, using zero-inflated negative binomial models accounting for spatial heterogeneity and KDE-based hotspot detection. Their approach considered the proximity of road intersections, which confirmed that the close presence of intersections explains accident counts in urban road. 

In a related study from an LMIC urban context (Table~\ref{tab:comparative_summary}), \cite{francis2021investigation} used multiple correspondence analysis and hierarchical cluster analysis to identify motorcycle injury hotspots in Dar es Salaam, Tanzania. They found three distinct hotspot clusters characterized by different road infrastructure attributes: trunk roads with unseparated two-way roads were associated with more severe injuries, while feeder roads with traffic control measures had less severe outcomes. This indicates that infrastructure attributes distinguish high-risk locations in LMIC urban settings. Despite these advances, spatial analysis of PTW collisions has received limited attention compared to four-wheeler crash research. Previous studies have not extensively quantified the extreme spatial concentration patterns specific to PTW riders, nor have they validated these patterns through feature importance analysis. 

Other recent studies illustrate complementary spatial strategies for two-wheeler safety. \citet{JIANG2020292} applied association rule mining with parameter optimization to identify fatal-injury factors in motorcycle crashes, then mapped their spatial concentration using GIS. Their sequence---identifying injury-severity factors first, then locating them spatially---differs from the present approach, which identifies where collision-associated windows concentrate and then uses XGBoost to examine which behavioral factors, particularly TP, are associated with that concentration. This reversal is necessary because the research question here is not which factors lead to fatal injury, but whether and how cognitive stress modulates the degree of spatial concentration at a fixed hotspot. \citet{KUO2024199} compared e-bike and motorcycle crash risk using geographically weighted regression (GWR) and multiscale GWR (MGWR), with KDE used only for initial surface generation. MGWR outperformed both GWR and OLS for e-bike crashes, and e-bike risk was associated with schools, supermarkets, intersections, and elderly populations, whereas motorcycle risk was associated with restaurants and intersections. Relative to this bandwidth-based approach, the DBSCAN + 2D histogram framework used here avoids bandwidth selection entirely---an advantage when risk is extremely localized (98.9\% in two zones), a condition under which bandwidth-driven methods may either over-smooth the primary hotspot or fragment it into noise. \citet{SONG2021184} similarly paired Getis-Ord Gi* hotspot detection with a latent class random parameter logit model for pedestrian injury severity, showing that hotspot identification can be integrated with formal heterogeneity modeling. The present study extends this logic by pairing DBSCAN with XGBoost, shifting the focus from injury severity to the behavioral modulation of spatial concentration under cognitive stress.

\subsection{Machine Learning for Crash Risk Prediction}

Machine learning-based feature importance methods, particularly gradient boosting frameworks such as XGBoost, have been increasingly applied to identify key predictors of crash risk in four-wheeler contexts \citep{MA2023107244, yang2022predicting}, offering interpretable rankings of behavioral and environmental contributors. These approaches enable researchers to move beyond predictive accuracy toward understanding the factors that most influence collision occurrence. However, such methods have rarely been applied to PTW data, and have not previously been combined with spatial clustering to validate where behavioral risk factors manifest geographically. Our study addresses this gap by pairing XGBoost-based feature importance with DBSCAN spatial clustering, providing both behavioral and spatial evidence for an integrated risk model.

\subsection{Validity of the PTW Simulator for Behavioral and Spatial Inference}
\label{subsec:simulator_validity}

High-fidelity driving simulators provide a controlled environment for studying TP effects on rider behavior while eliminating real-world crash risks and enabling high-resolution data acquisition \citep{PAWAR202229, 
LI2019288}. A legitimate concern is whether simulator-observed behavior accurately represents real-world riding. A systematic review of 44 studies directly comparing simulator and real-world driving confirmed that simulators achieve relative validity for key behavioral measures, with simulator-observed behavioral differences between conditions reliably 
mirroring those observed in naturalistic settings \citep{WYNNE2019138}. Research has established that driving simulators offer relative validity under TP conditions \citep{PAWAR202229}. Although the absolute magnitude of certain behaviors may differ between simulated and naturalistic settings, the underlying patterns of TP-associated adaptations remain consistent: elevated speeds, more frequent lane changes, increased braking intensity, and greater vehicular variability emerge in both environments 
\citep{PAWAR202229, Bham04032018, LI2019288}. This evidence supports the ecological validity of using simulators to study TP-associated behavioral changes in PTW riders. While driving simulators have been extensively validated for four-wheeled vehicles, PTW simulators present unique challenges due to differences in balance control, rider posture, lean dynamics, and risk perception~\citep{PAWAR202229, WYNNE2019138}. Studies have shown that PTW simulators provide relative validity for behavioral measures such as speed, braking, and 
steering control, though absolute magnitudes may differ from real-world riding~\citep{Bham04032018, LI2019288}. The fixed-base nature of the simulator used in this study means that the motion feedback is limited compared to 
on-road riding. Accordingly, the findings of this study should be interpreted as collision-associated behaviors in a simulator environment rather than direct estimates of real-world crash 
distributions.

\subsection{Research Gaps and Our Contribution}

This review indicates several key research gaps: (i) the absence of TP-focused behavioral analysis in PTW safety research, (ii) limited understanding of spatial risk concentration patterns for PTW collisions, (iii) lack of quantitative validation linking spatial features to collision risk, and (iv) lack of high-resolution spatial analysis of PTW collision risk using simulator data. (v) lack of integration between machine learning feature importance and spatial clustering for PTW crash risk analysis.

The current study addresses these gaps through a comprehensive spatial analysis of PTW collision risk. Table~\ref{tab:comparative_summary} provides a comparison between prior approaches and our spatial analysis framework. Our analysis of 129,209 labeled multivariate time-series sequences from 51 riders under controlled TP conditions indicates that: (i) 98.9\% of collision windows concentrate in just two spatial hotspots, with a single primary hotspot accounting for 92.8\% of incidents; (ii) TP (0.76) is the most influential behavioral feature of collision risk; and (iii) targeted interventions on 12 identified hotspots address 99.9\% of collision risk.

\section{Methodology}
\label{sec:methodology}

\subsection{Experimental Design and Data Collection}
\label{simulator}

\subsubsection{Research Approach}

\begin{figure}[t]
    \centering
    \includegraphics[width=0.85\textwidth]{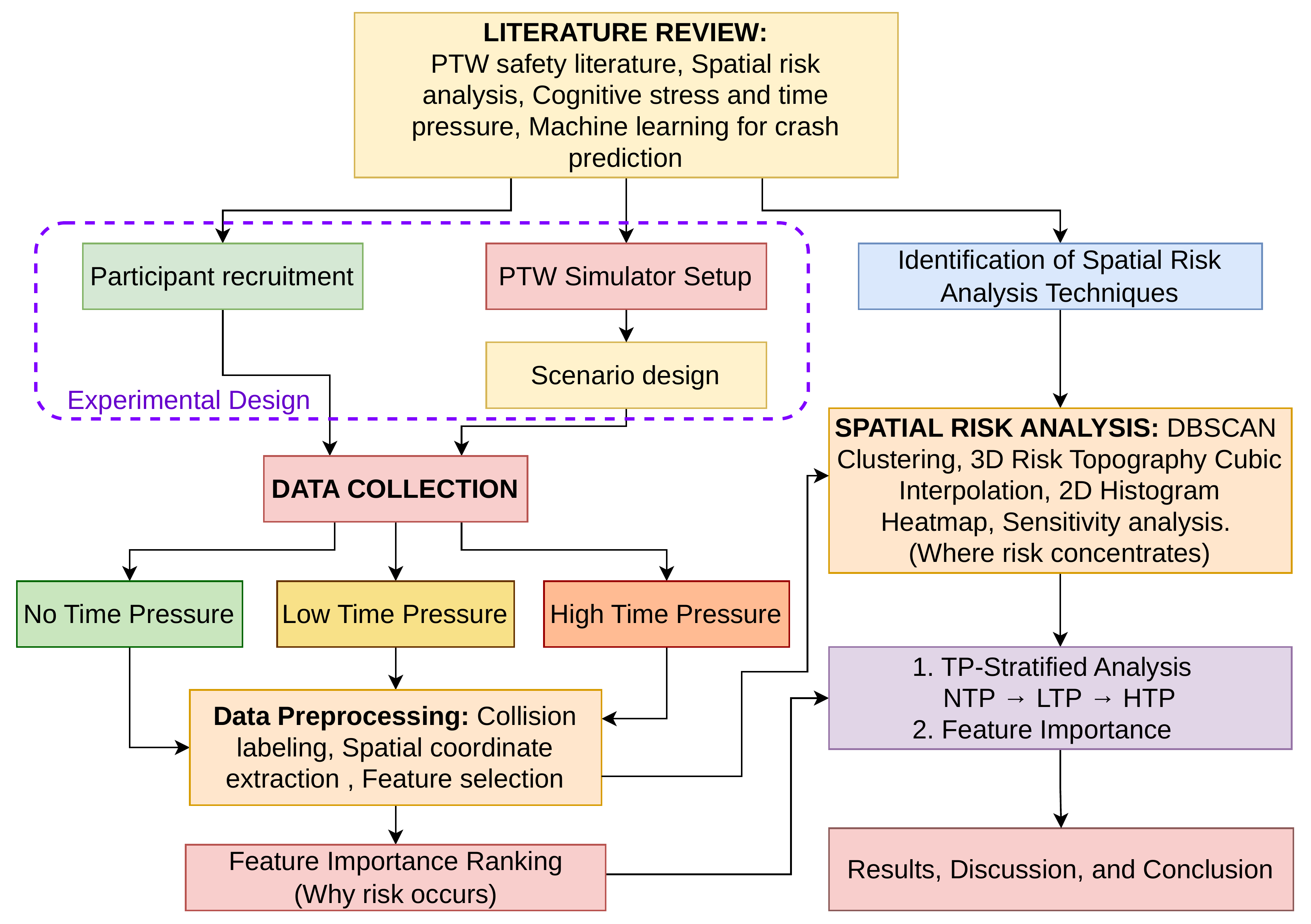}
    \caption{Research methodology flowchart for the current study.}
    \label{fig:research_flowchart}
\end{figure} 

The overall research methodology is illustrated in Fig.~\ref{fig:research_flowchart}. Following a literature review on PTW safety, spatial risk analysis, and cognitive stress, three TP conditions (NTP, LTP, HTP) were defined. Riding data were collected from 51 participants using a high-fidelity PTW simulator, yielding 129,209 feature windows extracted via sliding window segmentation from 153 riding sessions (51 riders × 3 TP conditions). Data preprocessing included temporal window segmentation, collision labeling, and spatial coordinate extraction. Spatial risk analysis using DBSCAN clustering, 3D topography, and 2D heatmaps was performed to identify collision hotspots. XGBoost-based feature importance analysis was employed to identify behavioral predictors of collision occurrence. TP-stratified analysis was conducted to examine how cognitive stress modulates spatial concentration of collision risk.

\subsubsection{Simulator Setup}
\label{subsec:simulator_setup}

All experimental sessions were conducted on a static PTW simulator platform (Tecknotrove System (I) Pvt Ltd)~\citep{Technotrove}, situated at the 
institute's simulator facility (Fig.~\ref{fig:Participant_Performing_Test}). 
The setup is based on an instrumented Honda motorcycle chassis with functioning throttle, clutch, brake, steering, gear selector, and handbrake 
controls, closely replicating the ergonomic layout of a real motorcycle. The visual scene is presented across three 50-inch LED monitors that together 
provide a 180° panoramic view, along with a 24-inch display for the instructor. Sensor data—captured through potentiometers, load cells, and 
optical encoders—are logged continuously at a minimum rate of 100 Hz. The simulator includes a three-degree-of-freedom (3-DOF) motion platform that 
reproduces acceleration and vibration cues, enhancing the sense of immersion. A proprietary simulation suite manages traffic behavior, scenario scripting, 
and dynamic events, allowing reproduction of varied urban and highway conditions. Detailed technical specifications are provided in the published 
companion study~\citep{Shevtekar2026TRF}. 

This ISO-compliant platform offers a controlled, repeatable, and safe environment for studying rider behavior, 
cognitive workload, and collision risk.

\subsubsection{Simulated Scenarios}

\begin{figure}
    \centering
    \begin{subfigure}{0.47\textwidth}
        \centering
        \includegraphics[width=\textwidth]{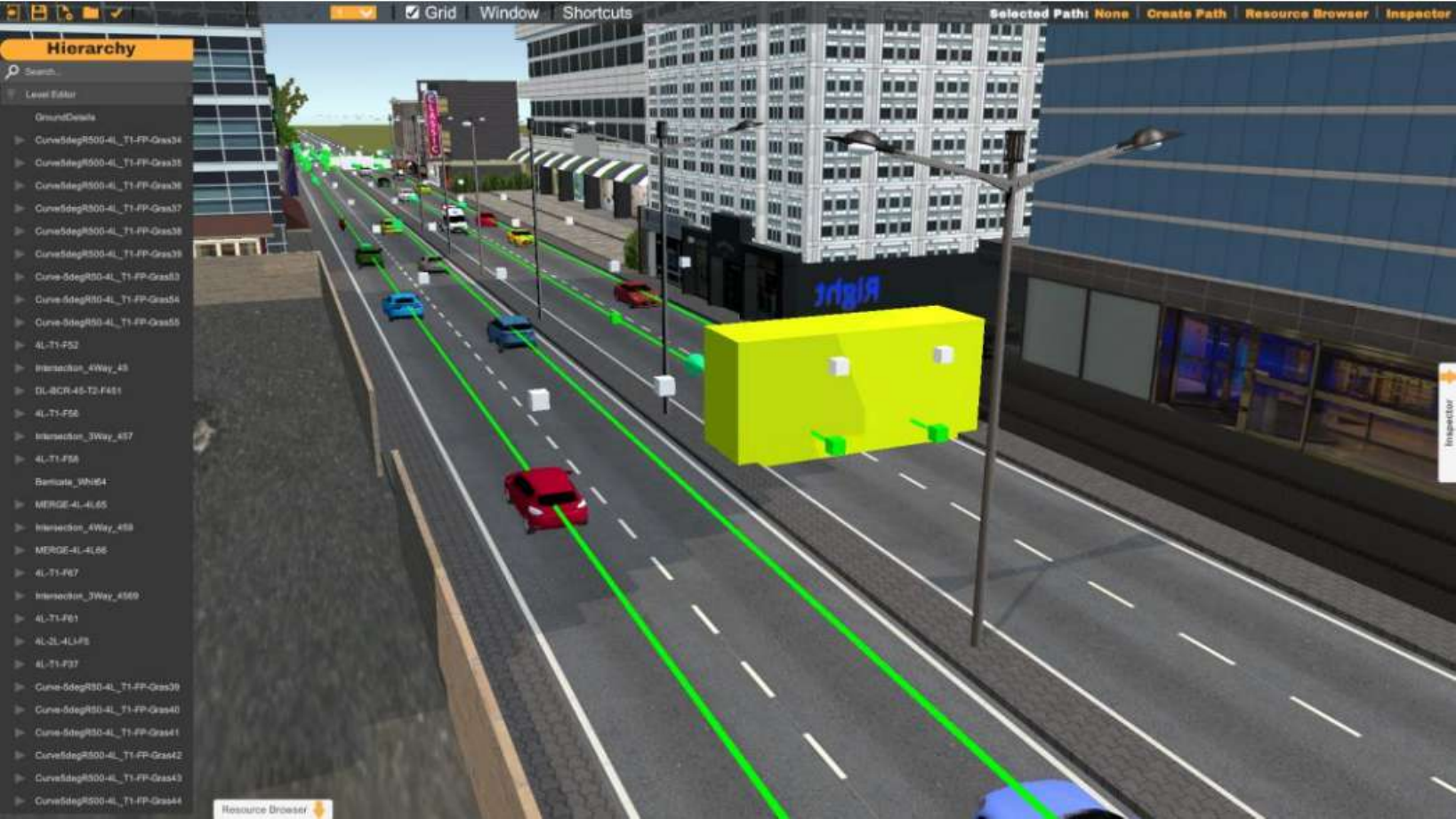}
        \subcaption{Main route showing intersections and conflict areas}
        \label{fig:simulated_scenarios:a}
    \end{subfigure}
    \hfill
    \begin{subfigure}{0.47\textwidth}
        \centering
        \includegraphics[width=\textwidth]{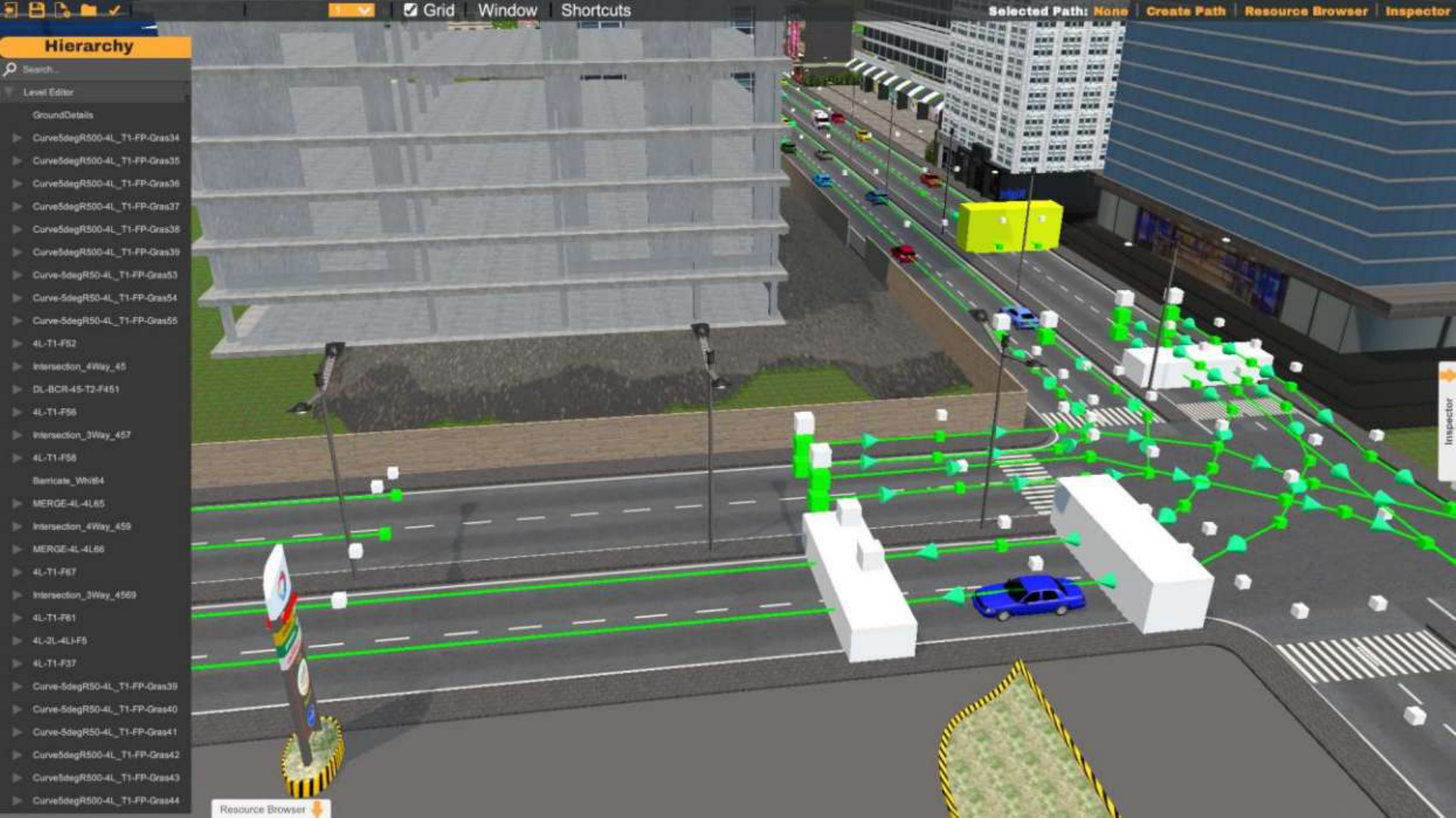}
        \subcaption{AI vehicle events generating dynamic interactions}
        \label{fig:simulated_scenarios:b}
    \end{subfigure}
    
    \vspace{1em}
    
    \begin{subfigure}{0.47\textwidth}
        \centering
        \includegraphics[width=\textwidth]{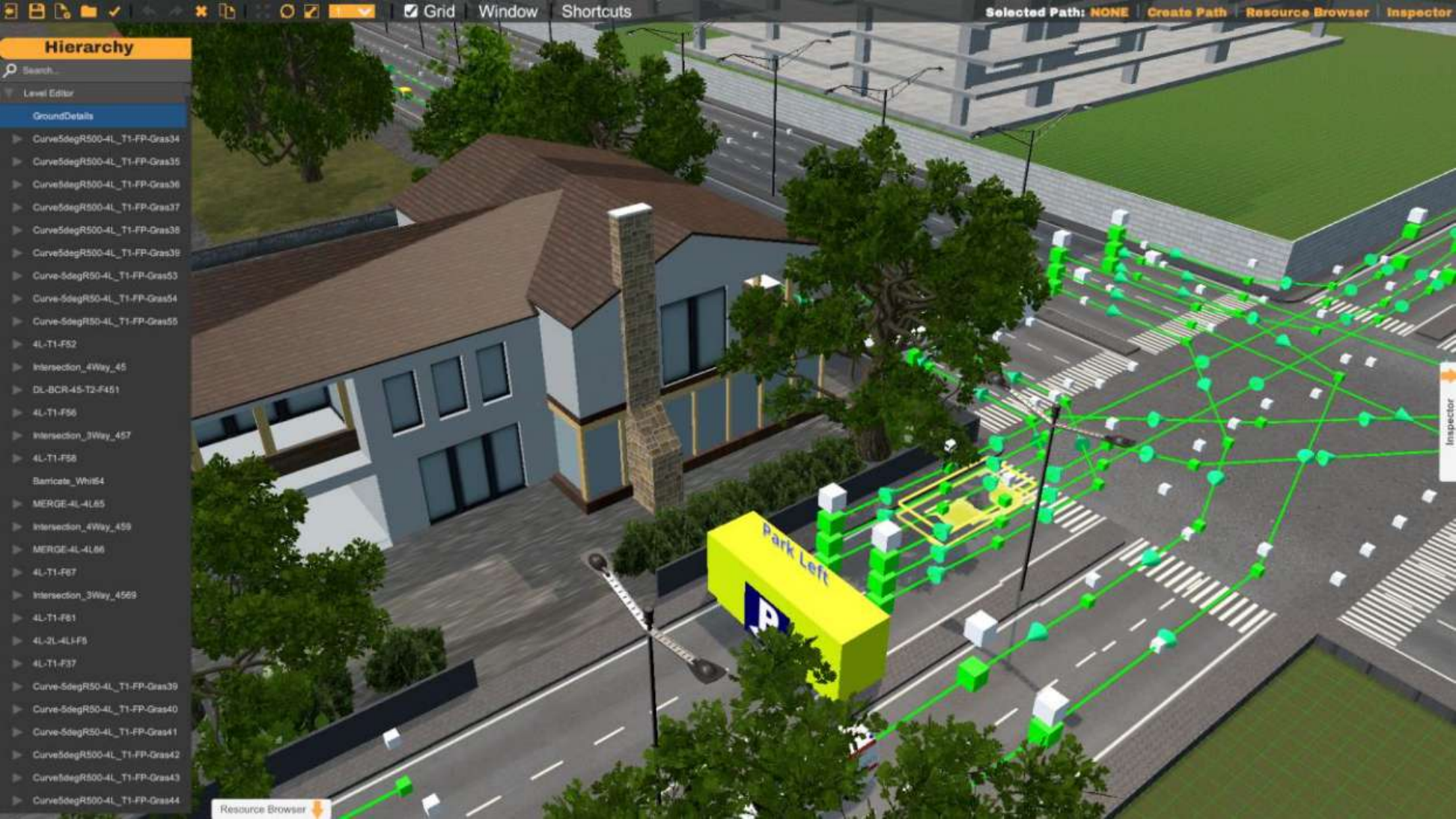}
        \subcaption{Direction changes and detour cues along the route}
        \label{fig:simulated_scenarios:c}
    \end{subfigure}
    \hfill
    \begin{subfigure}{0.47\textwidth}
        \centering
        \includegraphics[width=\textwidth]{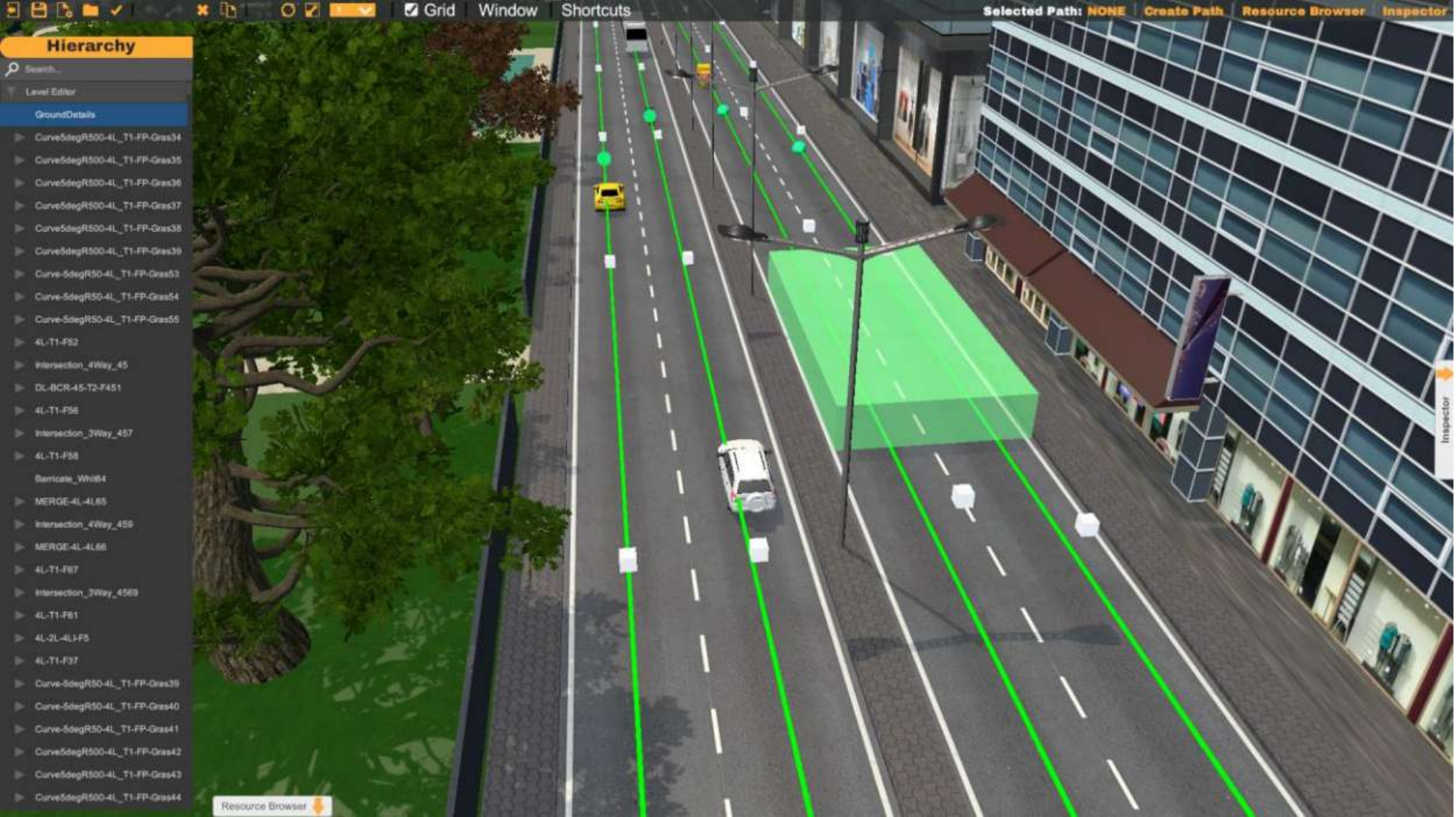}
        \subcaption{Speed adjustment prompts near sensitive zones}
        \label{fig:simulated_scenarios:d}
    \end{subfigure}
    
    \caption{Representative views of the simulated riding environment.}
    \label{fig:simulated_scenarios}
\end{figure}

Roadway geometric design refers to the physical layout of a road, including its horizontal alignment (the geometric path of a road in plan view, composed of straight segments, called tangents, connected by curves), intersection configuration (how roads cross or merge, e.g., four-way signalized intersections, T-junctions, or merge points), and traffic-calming features (physical measures such as speed breakers used to reduce vehicle speed). These geometric properties influence collision risk because they determine sight distance (how far ahead a rider can see and react to hazards), required maneuvering space, and the complexity of decision-making at conflict points. Curve radius is the primary parameter governing horizontal curve design: it determines the maximum safe speed through a curve, since smaller radii require greater steering input and lower speeds to maintain vehicle stability, while larger radii permit smoother, higher-speed travel. Intersections are widely recognized as 
high-risk locations in road safety research, with prior studies indicating that the close presence of road intersections explains accident counts in urban road networks \citep{BRIZREDON2019105252}, and that crash hotspots cluster at specific infrastructure locations along road networks \citep{bil2019spatiotemporal}.

To study rider behavior and spatial collision risk under cognitive stress, a 4.8~km urban route was implemented on a high-fidelity PTW simulator. The route includes both undivided two-lane and four-lane divided segments, with a posted speed limit of 50~km/h, reflecting typical Indian urban traffic conditions. The scenario features a range of traffic events—pedestrian crossings, obstacle avoidance, intersection crossings, and car-following, designed to provoke real-time decisions, adaptive control, and risk-taking under different TP conditions. In terms of physical layout, the route comprised a mix of straight roadway segments, gentle curves (radius $\geq$ 50~m, consistent with urban arterial design standards), and tighter curves near intersections and lane merges. Key geometric features along the route included a four-way signalized intersection with a dedicated right-turn lane, a marked pedestrian crossing on a straight roadway segment, a right-turn lane at a secondary intersection, a speed breaker (a raised road hump used for traffic calming in Indian urban contexts), and a lane merge point where two lanes converge into one. Fig.~\ref{fig:simulated_scenarios} illustrates the key elements of the simulated environment.

Traffic events (pedestrian crossings, obstacle avoidance, intersection crossings, and car-following situations) were triggered based on the participant's location along the route, with events occurring at 
predefined geographic positions. The timing and locations of events were consistent across all participants and TP conditions to ensure experimental control. Events were manually designed rather than 
randomly generated.

\subsubsection{Participants}

\begin{table}
\centering
\scriptsize
\caption{Summary of participant characteristics (N = 51).}
\label{tab:participant_stats}
\renewcommand{\arraystretch}{1}
\begin{tabular}{@{}lll@{}}
\toprule
Variable & Level / Description & Mean (SD) or \% \\
\midrule
Age (yrs) & 18--42 & 26.4 (5.7) \\
Experience (yrs) & $\ge 2$ & 5.6 (3.1) \\
License & Valid PTW & 100\% \\
Education & University graduate / Final-year engineering student & 58.8\% / 41.2\% \\
Simulator Exp & No / Yes & 92.2\% / 7.8\% \\
Health & Medically fit & 100\% \\
\bottomrule
\end{tabular}
\end{table}

\begin{figure}
    \centering
    \includegraphics[width=0.40\textwidth]{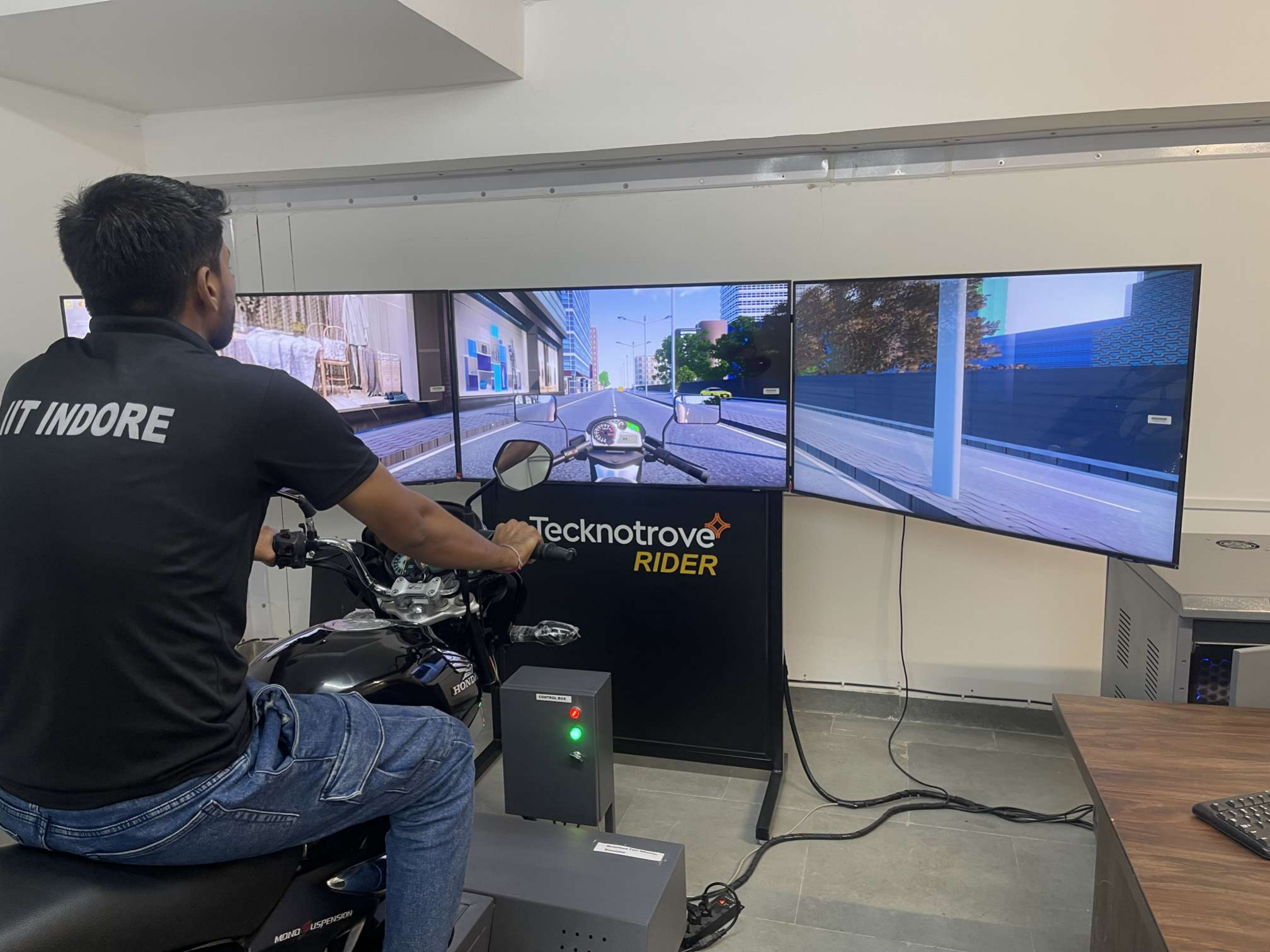}%
    \includegraphics[width=0.40\textwidth]{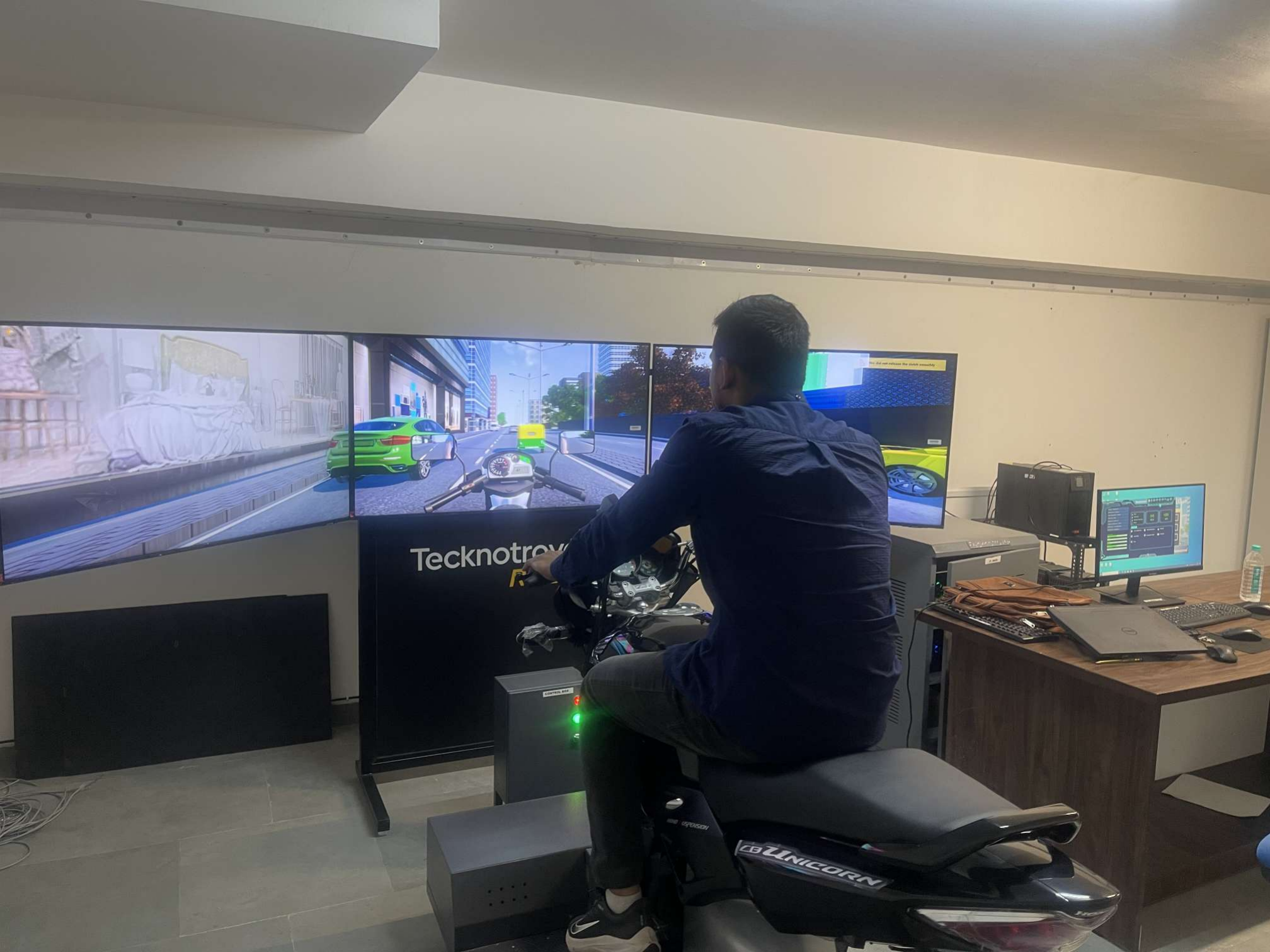}
    \caption{Participants riding the PTW simulator.}
    \label{fig:Participant_Performing_Test}
\end{figure}

The study enrolled fifty-one male riders who operated powered two-wheelers. Participant ages spanned 18 to 42 years (mean = 26.4, SD = 5.7). All riders held a valid two-wheeler license and had at least two years of riding experience (mean = 5.6, SD = 3.1). Every participant was medically fit, and most (92.2\%) had never used a riding simulator before. Table~\ref{tab:participant_stats} and 
Fig.~\ref{fig:Participant_Performing_Test} provide a comprehensive summary 
of participant demographics.

Three factors collectively justify the decision to study only male riders. First, male riders constitute the primary high-risk demographic according 
to national collision records. MoRTH reports indicate that male PTW fatalities represented roughly 86.0\% of PTW deaths in 
2019~\citep{morth2019}, 87.3\% in 2020~\citep{morth2020}, 86.4\% in 
2021~\citep{morth2021}, 86.2\% in 2022~\citep{morth2022}, and 85.2\% in 
2023~\citep{morth2023}, with deaths predominantly occurring among individuals aged 18--45 years throughout this period. The statistical significance of this male predominance is verified using two 
methods. A one-sample binomial test shows that the male fatality share (86\%) is significantly greater than an equal gender split ($p < 0.0001$). Furthermore, the application of a chi-square goodness-of-fit test to the
fatality data spanning five years demonstrates that this trend is statistically consistent and stable in each reporting year 
($\chi^2 = 262.3$, df = 5, $p < 0.0001$), with male fatalities consistently between 85.2\% 
and 87.3\%, never dropping below 85\% in any year.

Second, female representation among riders of manually geared PTWs remains 
scarce. Although women account for roughly 6\% of all motor vehicle license 
holders in India \citep{GUPTA2026108408, tripcentre2023roadsafety, 
atif2026modeling}, this share is significantly below parity. A one-sample 
binomial test reveals that the female licensing rate (6\%) falls substantially under equal gender participation ($p < 0.0001$), whereas the 
male licensing rate (94\%) exceeds it ($p < 0.0001$). Moreover, the percentage of women who operate manually geared motorcycles drops even 
further below the 6\% mark, driven by entrenched socio-cultural practices and practical obstacles that restrict female involvement in manual PTW 
riding \citep{tripcentre2023roadsafety}. As a result, the number of female riders possessing manual transmission skills and available for simulator-
based investigations is extremely limited. Third, the simulator's manual transmission design introduces a recruitment barrier. Because the high-fidelity PTW simulator replicates a manually geared motorcycle 
equipped with a functional clutch and gear controls, participants must already possess experience riding manual transmission PTWs. Considering 
how few female riders in India have acquired such experience, assembling a large enough female sample for reliable spatial risk analysis would be 
statistically impracticable.

Taken together, these considerations---the predominance of male fatalities, the statistically confirmed gender imbalance in both crash deaths and 
licensing, the scarcity of female riders using manual PTWs, and the simulator's requirement for manual transmission operation---led to the 
decision to enroll male participants. This approach ensured a sample of adequate size and statistical power for conducting meaningful spatial risk 
analysis. As female participation in PTW riding continues to grow globally, future investigations should incorporate female riders.

\subsubsection{TP Scenarios}

Each participant undertook three simulator rides, one for each TP condition: NTP, LTP, and HTP. These conditions were intended to simulate different degrees 
of cognitive and emotional demand that arise during time-constrained travel, such as a commute with a fixed arrival time. To provide a common motivational 
frame, participants were instructed to envision themselves riding to a university examination venue.

The three TP conditions were established as described below:

\begin{enumerate}
    \item NTP: Participants received ample time to finish the route, serving as the baseline or stress-free condition.
    
    \item LTP: Riders were given 90\% of the time allocated in the NTP condition to complete the same route (e.g., "Try not to be late").
    
    \item HTP: Riders received only 80\% of the NTP duration, accompanied by urgency cues such as "The exam gate may close soon" to elevate stress levels.
\end{enumerate}

The sequence in which TP conditions were presented was balanced across participants through a Latin square arrangement, minimizing potential order 
and learning effects. Identical traffic and road scenarios were maintained across all TP conditions, 
ensuring that any observed differences could be attributed to TP manipulation rather than variations in the driving environment.

\subsubsection{Capturing the Shift from Safe to Risky Riding: The Role of LTP}

The LTP condition plays an essential role in capturing how riders move from safe to risky behavior. Without this intermediate level, we only observe the two extremes—calm riding under NTP and highly stressed riding under HTP—missing the early warning signs of increasing risk. LTP closely mirrors everyday commuting situations where moderate TP causes mild speeding or small lane position errors. These early behavioral changes serve as warning signals that can help predict unsafe states before a crash occurs. By detecting these signals, safety systems can alert riders or trigger interventions before the situation becomes critical. Additionally, LTP data helps define practical stress limits for policymakers and riding instructors, allowing them to design preventive measures that keep riders from reaching the dangerous HTP state.

\subsubsection{Data Acquisition and Experimental Procedure}

\begin{figure}
    \centering
\includegraphics[width=0.73\textwidth]{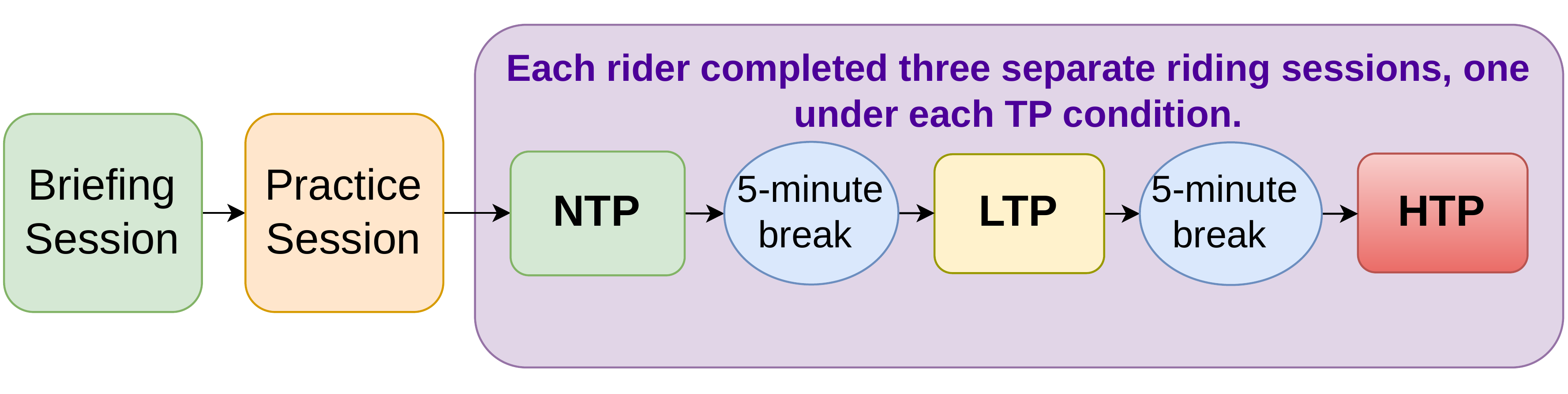}
    \caption{Flow of dataset collection and experimental design.}
    \label{fig:experiment_flowchart}
\end{figure}

We followed a structured experimental protocol to systematically capture behavioral differences under cognitive stress. Fig.~\ref{fig:experiment_flowchart} illustrates the four sequential phases for each participant: (1) Briefing: Participants were given a standardized introduction that included familiarization with the simulator, guidance on operating the throttle, brake, clutch, gear selector, and steering, and an overview of the study objectives. Informed consent and demographic details were obtained prior to the start of the experiment. (2) Practice Session: Participants completed a 5–10 minute practice ride to 
become accustomed to the simulator setting. Data collected during this session 
were not included in any subsequent analysis. (3) Main Task: Every participant performed three riding tasks, one for each predefined TP condition: NTP, LTP, and HTP. The sequence of sessions was counterbalanced, and traffic and road environments remained identical across all conditions. (4) Inter-Session Rest: Participants were provided a 5–8 minute pause between 
consecutive rides to minimize fatigue, maintain stable cognitive load, and to maintain emotional consistency before the subsequent session.

Ethics and Informed Consent: Every participant gave informed consent before taking part, and the study received approval from the Institutional Ethics 
Committee.

Prior to the experiment, participants were screened for susceptibility to simulator sickness using the Simulator Sickness Questionnaire (SSQ). No participants reported significant simulator sickness during the experiment. Participants were allowed to rest between sessions, and any session could be terminated if discomfort was reported. A 5–8 minute 
rest period between rides helped stabilize cognitive load and prevent fatigue-related effects.

\subsection{Overview of the Simulator Dataset Collected Under TP}
\label{sec:Dataset_Details}

The dataset used in this study was originally collected and described in a published companion study in \textit{Transportation Research Part F: Traffic Psychology and Behaviour}~\citep{Shevtekar2026TRF}, which examined the behavioral relationship between TP, fuel efficiency, and collision risk. The present study applies this dataset to address a distinct 
research question: the spatial distribution of collision-associated windows and the identification of coordinate-specific hotspots through DBSCAN 
clustering and XGBoost feature importance analysis. Data were gathered using a high-fidelity PTW simulator. All 51 participants completed three rides, one under each TP condition (NTP, LTP, and HTP), yielding a total of 153 simulator sessions (51 participants × 3 conditions).

To analyze short-duration behavioral evolution preceding and surrounding collision events, riding observations were represented using temporal exposure windows (960~ms with 50\% overlap) rather than discrete physical collision events. This representation aligns with spatial concentration analysis, which emphasizes where and for how long collision-associated conditions occur rather than estimating independent crash frequency. Because adjacent windows may originate from a single physical collision episode (e.g., impact, sliding, and post-impact phases), hotspot percentages reported throughout the manuscript represent the proportion of collision-associated spatial exposure windows rather than independent crash counts. Accordingly, results should not be interpreted as event-level crash frequencies and should not be directly compared with field studies reporting independent collision events.

A total of 69 high-resolution variables were captured by the simulator, including precise spatial position data (X, Y, Z coordinates) essential for hotspot detection. Following the exclusion of collision-related variables to prevent label 
leakage, a total of 64 features were retained for use as model inputs. These features span vehicle controls, performance metrics, lighting and indicators, behavioral violations, traffic rule violations, time context, spatial position, motion and proximity, and brake force. Full details of the feature set are available in the companion study~\citep{Shevtekar2026TRF}. The binary target variable, \textit{Target} (0 = no collision, 1 = collision), was formed by merging several collision-related indicators (e.g., \textit{Collision Info}, \textit{Collision with other vehicles}, \textit{Collision with objects other than vehicles}, \textit{Collision with pedestrians}) into a single outcome. In the simulator, a collision is any physical contact between the participant's PTW and another vehicle, a pedestrian, or a roadside object. Such events are registered immediately by the simulation software and are programmed to represent safety-critical events analogous to real-world crashes rather than near-misses, providing a direct binary measure of safety failure. This formulation supports modeling of how cognitive stress modulates collision risk across scenarios, enabling predictive safety analytics and the design of proactive interventions.

\subsection{Collision Type Composition}
\label{subsec:collision_types}

The binary target variable combined all collision types (vehicle, object, and pedestrian collisions) into a single outcome. While disaggregation 
by collision type could provide additional insights into mechanism-specific risk patterns, the simulator recorded collision events using categorical 
codes that were not mutually exclusive. Approximately 16\% of collision-associated windows contained multiple collision type indicators 
(e.g., simultaneous vehicle and object collisions), preventing clean disaggregation into independent categories. Future research using mutually exclusive collision categories could examine whether different 
collision mechanisms exhibit distinct spatial patterns. Given that the primary hotspot contained 92.8\% of collision-associated windows across 
all collision types, the observed spatial concentration is likely to reflect a general pattern rather than being driven by a single collision 
mechanism.

\subsection{Terminology}
\label{subsec:terminology}

To ensure clarity and avoid ambiguity, the following terms are defined as used throughout this manuscript. Because the analysis is based on simulator-derived collision-associated windows rather than exposure-normalized crash counts, terminology is carefully defined to avoid overstatement.

\begin{enumerate}

    \item Collision window: A 960~ms temporal exposure window during which at least one collision event was recorded by the 
    simulator. Multiple overlapping windows may represent a single physical collision episode.
    
    \item Collision-associated window: Synonymous with collision window; used to emphasize the window-based unit of analysis and to 
    avoid implying that each window represents an independent crash.
    
    \item Collision exposure density: The proportion of collision-associated windows within a given spatial area, reflecting 
    both the duration and spatial persistence of collision-associated conditions. This is the primary metric reported in this study.
    
    \item Spatial concentration: The degree to which collision-associated windows are clustered within a small number of 
    spatial zones rather than distributed uniformly across the route. Reported as the percentage of collision-associated windows contained 
    within identified clusters.
    
    \item Collision risk: Used in this study to refer to the relative likelihood of collision-associated windows across different 
    conditions, as inferred from simulator-recorded collision events. This term does not imply exposure-normalized crash probability.
    
    \item Collision probability: Used only when reporting window-level proportions (i.e., the fraction of windows labeled as 
    collisions within a given condition). This is a surrogate measure and is not equivalent to real-world crash probability.
    
    \item Hotspot / collision cluster: A spatially contiguous group of collision-associated windows identified through DBSCAN clustering. Hotspots may be localized (confined to a small area) or extended (spanning a wide longitudinal range while remaining confined 

\end{enumerate}

Throughout this manuscript, findings are reported in terms of collision exposure density and spatial concentration rather than exposure-normalized 
crash probability. This distinction is important because the simulator environment does not provide exposure data (e.g., vehicle-kilometers 
traveled per spatial unit), and the overlapping window structure means that adjacent observations are not statistically independent. Therefore, the results should be regarded as surrogate safety indicators 
derived from a controlled simulator setting rather than as direct estimates of real-world crash frequency.

\subsection{Unit of Analysis}

The unit of analysis is a 960 ms overlapping time window extracted from continuous simulator trajectories, rather than a discrete physical crash event, because collision risk in simulator data 
evolves continuously and a single physical collision may persist across multiple adjacent windows (e.g., impact, sliding, and post-impact periods).

A total of 153  sessions (51 participants × 3 
conditions) were generated through the experimental protocol, with data recorded at 100 Hz. The continuous trajectories from the simulator were partitioned into 960 ms windows (96 time steps) with 50\% overlap, producing 129,209 windows. A window received the label Target = 1 when a collision 
occurred within it; otherwise, it was assigned Target = 0. Because the simulator generates continuous riding trajectories, collision risk evolves continuously over time rather than as isolated instantaneous events. To represent this temporal behavior, overlapping windows were used, meaning that a single physical collision may contribute multiple adjacent collision windows (e.g., impact, sliding, and immediate post-impact periods).

For spatial hotspot analysis using DBSCAN, each collision window was treated as an independent spatial observation because the objective was to characterize where collision-related risk exposure concentrates within the riding environment rather than estimate counts of independent physical crashes. This window-based spatial exposure approach is consistent with surrogate safety measure methodologies in transportation research, where near-miss events and risk exposure durations are used as valid proxies for crash frequency in controlled environments \citep{tarko2009, hyden1987development}. Such approaches are particularly appropriate when physical crash sample sizes are insufficient for density-based spatial clustering, as surrogate measures provide statistically richer spatial distributions while preserving the underlying risk patterns \citep{tarko2009}. The use of collision windows as spatial observations is also consistent with established hotspot analysis approaches that focus on identifying spatial concentration patterns and elevated risk regions \citep{chainey2005gis,bil2019spatiotemporal}. 

Therefore, hotspot percentages reported throughout this study represent concentrations of collision windows (i.e., spatial risk exposure duration) rather than independent crash frequencies. This representation captures the spatial persistence of collision-related risk within the simulator environment and may not be directly comparable to event-level crash statistics reported in field studies.

\subsection{Spatial Risk Analysis Methods}

\subsubsection{DBSCAN Clustering for Hotspot Detection}

To identify spatial collision hotspots, we employ Density-Based Spatial Clustering of Applications with Noise (DBSCAN) \citep{ester1996density}. DBSCAN clusters collision coordinates according to density and requires two parameters: eps (epsilon, represented as $\varepsilon$), which sets the 
neighborhood radius, and min\_samples, which defines the minimum number of points needed to establish a dense cluster. The eps parameter sets the maximum distance at which two points are treated 
as neighbors. A lower eps value yields a greater number of smaller clusters, 
whereas a higher eps value combines nearby points into larger clusters. In contrast to K-means, DBSCAN does not need the number of clusters to be 
specified beforehand and is capable of detecting hotspots with irregular 
shapes. Optimal parameters (eps = 0.3, min\_samples = 5) were determined through grid search, maximizing the silhouette score \citep{rousseeuw1987silhouettes} (ranging from $-1$ to $+1$, with higher values indicating better-separated, more internally cohesive clusters). The min\_samples parameter was set to 5, following the standard rule of thumb for DBSCAN (min\_samples $\geq$ dimensionality + 1, where dimensionality = 2 for X-Y coordinates) \citep{ester1996density}. Grid search over min\_samples values of 3, 5, and 10 confirmed that min\_samples = 5 maximized the silhouette score (0.645), providing the optimal balance between cluster cohesion and separation. Grid search with silhouette score is a standard approach for DBSCAN parameter optimization \citep{monko2023optimized, GUO2024112286, zhang2024identification}.

Prior to DBSCAN clustering, the X and Y coordinates were standardized using StandardScaler (zero mean, unit variance) to ensure comparable scales for distance-based clustering. The eps parameter of 0.3 was applied in this standardized space, where unit distances represent standard deviations from the mean. The X coordinates span approximately 809.7 units in original scale, while Y coordinates span approximately 2.7 units; standardization ensures that both dimensions contribute equally to distance calculations. Because eps is defined in standardized (z-score) units following per-axis StandardScaler normalization, and because X and Y were standardized independently using their own respective standard deviations, eps = 0.3 does not correspond to a single fixed physical distance in meters; rather, it represents a neighborhood radius of 0.3 standard deviations along each axis in the rescaled coordinate space. Following cluster assignment, cluster labels were mapped back to original (X, Y) coordinates for interpretation and reporting in Section~\ref{sec:Results}.

\subsubsection{Three-Dimensional Risk Topography}

Three-dimensional risk topography visualizes collision density as elevation on X-Y coordinate axes. The surface is generated using cubic interpolation via the scipy.interpolate.griddata method, which creates a smooth continuous elevation surface from discrete collision points. Peak elevations correspond to high-risk zones, while valleys indicate low-risk areas. This visualization complements DBSCAN clustering by revealing spatial gradients and risk concentration patterns.

\subsubsection{Two-Dimensional Risk Heatmap}

To generate a continuous visualization of collision probability, we use a 2D histogram with 80×80 spatial bins, where each bin's color intensity represents the weighted count of collision windows. This method creates a discrete grid-based risk surface that complements the DBSCAN clustering results by revealing spatial gradients and risk concentration patterns across the environment.

\subsection{Feature Contribution Analysis with XGBoost}

To complement the spatial clustering findings and identify the predictive drivers of collision occurrence, we employ XGBoost (eXtreme Gradient Boosting). XGBoost is selected over alternative ensemble methods because: (i) it has been extensively validated for spatial crash risk analysis, (ii) it provides stable feature importance rankings across random seeds, and (iii) it enables approximate ranking of predictive contribution to collision prediction. The model is trained on the full set of 64 spatial and kinematic features. Feature importance is computed using gain-based importance, which measures the average improvement in accuracy when a feature is used for splitting. Correlation analysis examines pairwise relationships among features to identify interdependencies between spatial, kinematic, and behavioral variables.

XGBoost Configuration: The following hyperparameters were applied to the model: 
n\_estimators = 100, max\_depth = 6, learning\_rate = 0.1, subsample = 0.8, colsample\_bytree = 0.8, objective = binary:logistic, and eval\_metric = 
logloss. To ensure reproducibility, a fixed random seed (random\_state = 42) was set. Feature importance was computed using the default gain importance type. Stratified 5-fold cross-validation was performed with stratification 
at the rider level to prevent data leakage from the same rider appearing in both training and validation sets. Adjacent windows within the same session are temporally correlated, and rider-level grouping ensures that the reported feature importance estimates are not inflated by within-rider correlation. Although predictive performance was not the primary objective, classification metrics were computed to indicate that feature importance estimates were derived from a sufficiently informative model.

\subsection{Operational Definitions of Behavioral Features}
\label{subsec:feature_definitions}

The simulator captured 69 high-resolution variables, and 64 of these were kept as model inputs once collision-related variables were removed to avoid 
label leakage. These features span vehicle controls, kinematics, behavioral violations, traffic rule violations, and contextual factors. 
To ensure reproducibility and interpretability, operational definitions and thresholds for behavioral features are provided in Table~\ref{tab:feature_definitions}. Definitions were based on the simulator's built-in event detection algorithms, which were configured according to standard traffic rules and validated through manual inspection of a random sample of 2,000 windows by two independent 
experts (Cohen's $\kappa$ = 0.87).

\begin{table}[t]
\centering
\caption{Operational definitions of key behavioral features.}
\label{tab:feature_definitions}
\scriptsize
\begin{tabular}{p{3.5cm}p{10cm}}
\toprule
\textbf{Feature} & \textbf{Operational Definition} \\
\midrule
Over-speeding & Exceeding the posted speed limit by more than 10\% for a continuous duration of $\geq$ 1 second. \\
Incorrect speed at intersections/junctions & Exceeding 30~km/h when approaching or traversing a signalized intersection (posted limit: 50~km/h). \\
Incorrect speed on speed breakers & Exceeding 20~km/h when traversing a speed breaker. \\
Improper gap maintenance & Maintaining a headway time of less than 1.5~seconds relative to the vehicle ahead. \\
Dangerous overtaking & Overtaking maneuver executed with less than 2.0~seconds of available gap time to the oncoming vehicle. \\
Turned without indication & Executing a lane change or turn without activating the turn indicator at least 3~seconds prior to maneuver initiation. \\
Incorrect lane driving & Crossing a lane boundary without signaling or drifting outside the designated lane for more than 2~seconds. \\
Wrong-side driving & Operating the vehicle on the opposite side of the road relative to the designated direction of travel. \\
Driving with handbrake applied & Operating the vehicle with the handbrake engaged while the vehicle is in motion. \\
Clutch riding & Maintaining continuous partial clutch engagement for more than 3~seconds while the vehicle is in motion. \\
Incorrect gear change sequence & Shifting gears in a sequence that does not follow the standard progressive order (e.g., skipping gears in an improper sequence). \\
Improper clutch release & Releasing the clutch abruptly such that the resulting acceleration exceeds 3~m/s$^2$. \\
Gear shift without clutch & Changing gear without disengaging the clutch. \\
Correct gear before moving off & Selecting an appropriate starting gear (1st or 2nd) before initiating forward motion. \\
Smooth releasing of clutch & Releasing the clutch gradually such that the resulting acceleration remains below 1.5~m/s$^2$. \\
Crossed white line & Crossing a solid white line separating lanes or marking the roadway edge. \\
Crossed yellow line & Crossing a solid yellow line separating opposing traffic directions. \\
Crossed stop line & Crossing a stop line at a signalized intersection after the signal has turned red. \\
Signal jumping & Entering an intersection after the signal has turned red, exceeding the stop line by more than 1~meter. \\
No-entry violation & Entering a roadway or lane marked with a no-entry sign. \\
U-turn violation & Executing a U-turn at a location where U-turns are prohibited. \\
No-parking violation & Stopping or parking in a designated no-parking zone. \\
\bottomrule
\end{tabular}
\end{table}

\subsection{Label Verification and Expert Assessment}

To verify the accuracy of collision labels generated by the simulator, we performed a structured validation process. A random sample of 2,000 windows was drawn from the full dataset of 129,209 
labeled multivariate time-series sequences and independently assessed by two 
experts in road safety and human factors (both male, postgraduate level). The experts applied a standardized protocol that relied on kinematic thresholds and observable crash indicators to identify collision windows. Agreement between the two raters was evaluated with Cohen's Kappa coefficient 
($\kappa$), which produced a value of 0.87. According to established benchmarks \citep{landis1977measurement}, this indicates almost perfect agreement. This concordance supports that the dataset labels provide a reliable foundation for spatial hotspot analysis.

\subsection{Justification for Methodological Choices}
\label{subsec:method_justification}

The analytical framework of this study combines DBSCAN clustering, three-dimensional (3D) risk topography, and two-dimensional (2D) histogram visualization. Each method was selected based on specific advantages over alternative approaches, as summarized in 
Table~\ref{tab:method_comparison}.

DBSCAN was selected over alternative clustering methods (e.g., K-means, hierarchical clustering) and 
density estimation approaches (e.g., kernel density estimation, KDE) for several reasons. First, unlike K-means, DBSCAN does not require 
pre-specifying the number of clusters, which is unknown a priori in crash hotspot analysis. Second, DBSCAN identifies outliers as noise 
rather than forcing every observation into a cluster, preventing sparse collision locations from distorting cluster boundaries. Third, 
DBSCAN can detect arbitrarily shaped clusters, which is essential for crash hotspots that may follow irregular road geometries. Fourth, 
unlike KDE, DBSCAN does not require bandwidth selection, which significantly influences hotspot boundaries and can be sensitive to 
edge effects. Recent comparative studies have demonstrated that DBSCAN effectively identifies crash hotspots in highly concentrated spatial distributions.

Three-dimensional risk topography was used as a complementary visualization method to reveal continuous spatial gradients in collision density that discrete cluster boundaries may obscure. While DBSCAN identifies discrete hotspots, the 3D surface provides a smooth, interpretable representation of 
risk concentration, showing how rapidly risk changes at hotspot boundaries. This visualization is particularly useful for identifying the steepness of risk gradients and the lateral extent of high-risk 
corridors.

The 2D histogram heatmap provides a grid-based representation of collision probability that complements both DBSCAN and 3D topography. Unlike DBSCAN (discrete clusters) and 3D topography (smoothed surface), the 2D heatmap preserves the discrete spatial distribution of collision windows while offering continuous color-based visualization. This three-method approach 
provides cross-validation of spatial concentration findings: all three methods independently identified the same primary and secondary hotspots, strengthening confidence in the robustness of the results.

\begin{table}
\centering
\caption{Comparison of analytical methods used in this study.}
\label{tab:method_comparison}
\scriptsize
\begin{tabular}{p{2.5cm}p{3.5cm}p{3.5cm}p{3.5cm}}
\toprule
\textbf{Method} & \textbf{Advantages} & \textbf{Limitations of Alternatives} & \textbf{Role in This Study} \\
\midrule
DBSCAN & No pre-specified clusters; identifies noise; handles irregular shapes & K-means requires K; KDE requires bandwidth; both sensitive to outliers & Primary hotspot identification \\

3D Risk Topography & Continuous gradients; reveals risk steepness & Discrete clusters miss gradients & Cross-validation; visualizes risk gradients \\

2D Histogram Heatmap & Preserves discrete distribution; continuous visualization & ---- & Cross-validation; spatial density visualization \\
\bottomrule
\end{tabular}
\end{table}

\section{Results}
\label{sec:Results}

This section presents the spatial distribution of PTW collision risk, identifying the spatial concentration patterns of two primary hotspots. The findings are structured to first establish spatial risk patterns, then complement these with feature importance analysis to identify variables with high predictive contribution.

\subsection{Spatial Risk Distribution and Hotspot Analysis}

\subsubsection{Hotspot Identification and Characterization}

\begin{table}
\centering
\footnotesize
\caption{Sensitivity analysis of DBSCAN to eps parameter (min\_samples = 5 fixed)}
\label{tab:dbscan_sensitivity}
\begin{tabular}{lccc}
\hline
\textbf{eps} & \textbf{min\_samples} & \textbf{Number of clusters} & \textbf{Cluster 0 concentration (\%)} \\
\hline
0.2 & 5 & 18 & 92.5 \\
0.3 & 5 & 12 & 92.8 \\
0.4 & 5 & 11 & 92.8 \\
\hline
\end{tabular}
\end{table}

\begin{figure}[t]
\centering
\includegraphics[width=0.80\textwidth]{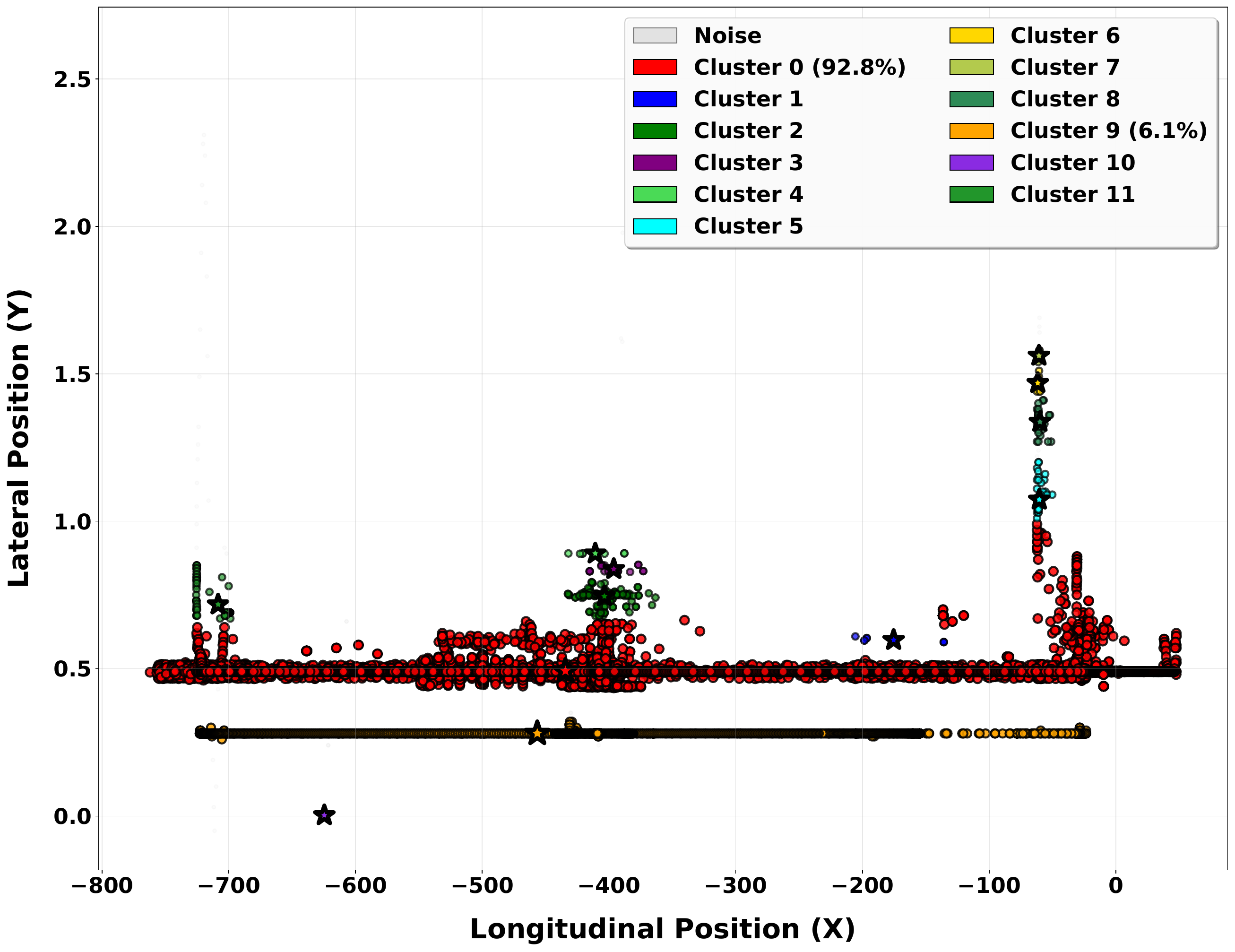}
\caption{Spatial distribution of identified risk hotspots showing primary (Cluster 0, 92.8\% of collision windows) and secondary (Cluster 9, 6.1\% of collision windows) hotspots with cluster centers.}
\label{fig:spatial_hotspots}
\end{figure}

DBSCAN clustering identified 12 distinct spatial zones across the simulated urban environment (using the selected eps = 0.3, min\_samples = 5 configuration; cluster count varies with eps, as shown in Table~\ref{tab:dbscan_sensitivity}), with two dominant clusters accounting for nearly all collision windows, shown in Fig.~\ref{fig:spatial_hotspots}. Cluster 0, the primary hotspot, contained 92.8\% of all collision windows. Cluster 9, the secondary hotspot, accounted for an additional 6.1\% of collision windows. Collectively, these two primary zones represented 98.9\% of total collision risk, leaving only 1.1\% of collision windows distributed across the remaining 10 clusters. The selected clustering solution (eps = 0.3, min\_samples = 5) demonstrated good internal validity, with a silhouette score of 0.645, indicating well-separated clusters.

To evaluate the robustness of hotspot identification, DBSCAN sensitivity was assessed across multiple parameter combinations surrounding the selected configuration (eps = 0.3, min\_samples = 5). As shown in Table~\ref{tab:dbscan_sensitivity}, the primary hotspot concentration remained highly stable, ranging from 92.5\% to 92.8\% across eps values of 0.2, 0.3, and 0.4. The proportion of collision windows captured by the primary hotspot is consistent across parameter ranges, indicating that the observed extreme spatial concentration is not an artifact of a specific DBSCAN parameter choice. The increase in cluster count at smaller eps values (eps = 0.2) reflects fragmentation of the sparse remaining 1.1\% of collision windows into smaller groups, while the dominant hotspot (Cluster 0) remains stable due to its high density. Conversely, larger eps values (eps = 0.4) merge some of the smaller clusters into noise or adjacent clusters, reducing total cluster count while preserving the primary hotspot concentration.

The primary hotspot (Cluster 0) spanned nearly the entire longitudinal field extent, ranging from X = -762.1 to 47.6, while showing lateral concentration between Y = 0.43 and 0.99. This indicates that risk is not uniformly distributed along the route but rather concentrated within a specific lateral corridor. Cluster 0 encompasses approximately 16.9\% of the total route length, yet concentrates 92.8\% of all collision windows. For context, \cite{bil2019spatiotemporal} found that real-world crash hotspots cover 6-8\% of road networks and contain approximately 50\% of crashes, highlighting the extreme spatial localization of PTW collision risk in our simulator environment. Cluster 9 covered a similar longitudinal range (X = -722.9 to -23.6) but with tighter lateral constraints between Y = 0.26 and 0.32, suggesting a narrower high-risk zone. The remaining 10 zones collectively represented 1.1\% of all collision windows, with each individual cluster containing less than 0.5\% of total risk. This extreme spatial concentration—nearly 99\% of collision windows in just two zones—substantially exceeds the spatial concentration reported in prior hotspot studies, where hotspots typically cover 6--8\% of the road network and contain approximately 50\% of crashes \citep{bil2019spatiotemporal}.

\begin{table}
\centering
\caption{Mapping of identified hotspots to simulator scenario features.}
\label{tab:hotspot_mapping}
\scriptsize
\begin{tabular}{lllll}
\toprule
\textbf{Cluster} & \textbf{X Range} & \textbf{Y Range} & \textbf{Extent} & \textbf{Scenario Feature} \\
\midrule
Cluster 0 & -762.1 to 47.6 & 0.43--0.99 & Extended & Lateral corridor overlapping the main intersection \\
Cluster 9 & -722.9 to -23.6 & 0.26--0.32 & Extended & Pedestrian crossing zone \\
Cluster 2 & -410 to -397 & 0.65--0.75 & Localized & Right-turn lane \\
Cluster 5 & -65 to -55 & 1.0--1.2 & Localized & Speed breaker zone \\
Cluster 11 & -720 to -695 & 0.6--0.8 & Localized & Lane merge point \\
\bottomrule
\end{tabular}
\end{table}

As shown in Table~\ref{tab:hotspot_mapping}, the identified hotspots correspond directly to specific geometric features in the simulator scenario, including intersections, pedestrian crossings, and lane merge points. This alignment indicates that the spatial concentration reflects genuine infrastructure-related risk patterns rather than random variation, consistent with prior evidence that intersections are primary crash locations in urban environments \citep{BRIZREDON2019105252}. This finding also aligns with evidence from LMIC urban contexts, where Francis et al. \cite{francis2021investigation} similarly found that infrastructure attributes—particularly intersection-adjacent and trunk road segments—distinguish high-risk locations for motorcycle injuries. The identified clusters exhibit two distinct spatial patterns: extended longitudinal corridors (Clusters 0 and 9) that span a wide longitudinal range while remaining confined to narrow lateral bands, and localized hotspots (Clusters 2, 5, and 11) that are both longitudinally and laterally compact. This distinction indicates that collision-associated 
risk concentrates across specific lateral positions (i.e., lanes or approach corridors) rather than at isolated points along the route.

\subsubsection{Three-Dimensional Risk Topography}

\begin{figure}[!t]
\centering
\includegraphics[width=0.9\textwidth]{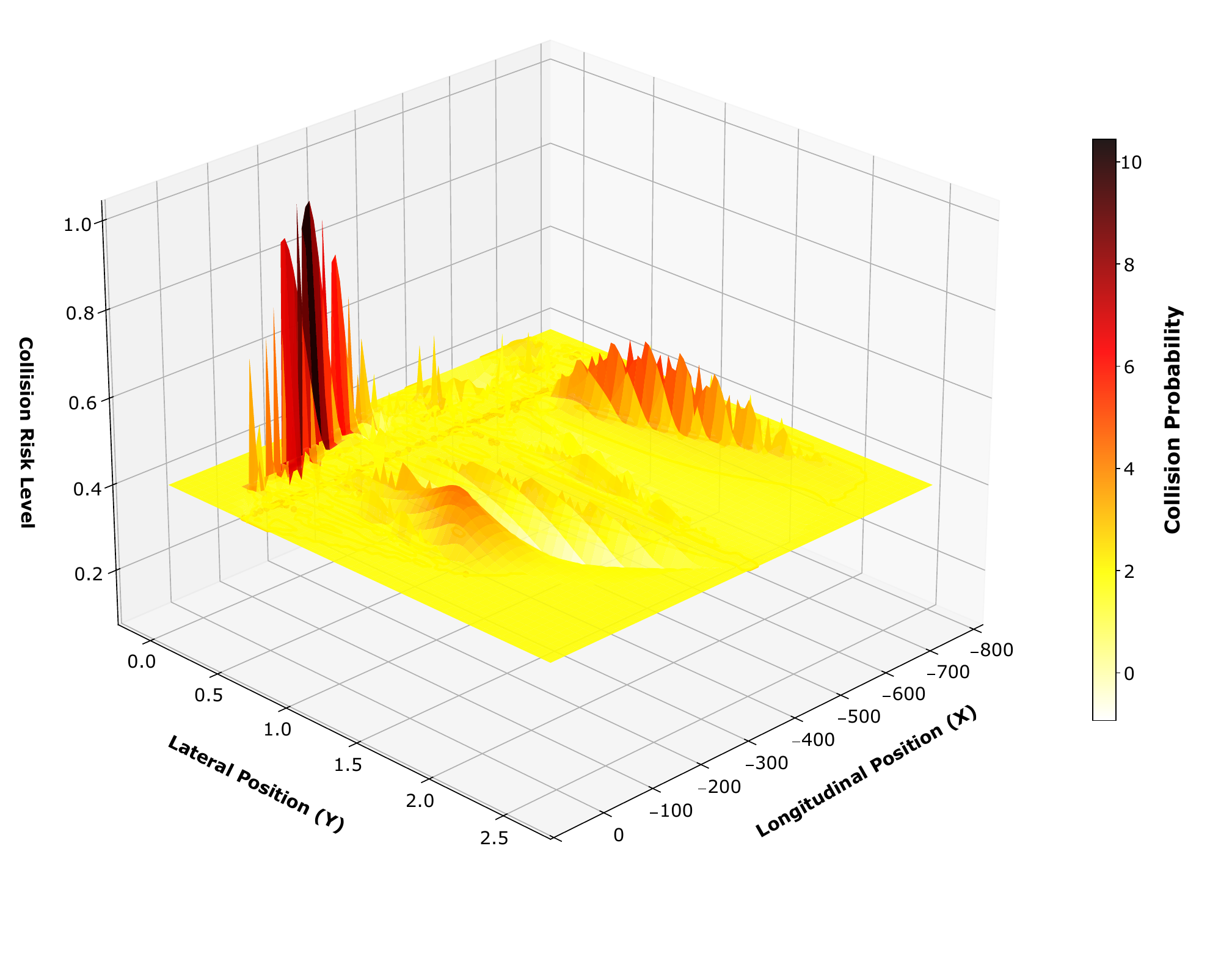}
\caption{Three-dimensional collision risk topography. Surface elevation represents collision density across longitudinal (X) and lateral (Y) field positions. Peak elevations correspond to the primary hotspot (Cluster 0, 92.8\% of collision windows) and secondary hotspot (Cluster 9, 6.1\% of collision windows), while flat regions indicate low-risk zones.}
\label{fig:3d_topography}
\end{figure}

The three-dimensional risk topography, created using cubic interpolation of collision points via the griddata method, provides a complement to the DBSCAN clustering results by visualizing collision density as an elevation surface (Fig.~\ref{fig:3d_topography}). In this representation, peak elevations correspond to areas of highest collision concentration, while valleys indicate low-risk zones. The resulting surface shows elevation peaks at the same locations as the two dominant DBSCAN clusters. Sharp elevation gradients correspond precisely with the two dominant hotspots identified through DBSCAN clustering. The highest peak, rising sharply from the surrounding terrain, aligns with Cluster 0, which contains 92.8\% of all collision windows. A secondary peak, notably lower in elevation but still distinct from baseline risk levels, corresponds to Cluster 9 with 6.1\% of collision windows. The remaining areas of the surface remain predominantly flat with only minor undulations, representing the other 10 clusters that collectively account for just 1.1\% of total risk.

The topographic visualization offers several insights beyond the cluster boundaries. First, the steepness of the elevation gradients indicates how rapidly risk changes at hotspot boundaries—suggesting that even small lateral or longitudinal deviations from the high-risk zone can reduce the probability of collision. Second, the narrow base of the primary peak indicates that the 92.8\% risk concentration is not diffuse, but tightly localized. Third, the relatively flat baseline across most of the environment reinforces that collision risk is not uniformly distributed but rather follows distinct topographic features. This multi-scale spatial analysis supports the view that collision risk follows highly localized topographic patterns rather than uniform field distribution. The visual alignment between the 3D elevation surface and the DBSCAN clusters provides cross-validation of our findings, indicating that the extreme spatial concentration (98.9\% in two zones) is robust to different analytical approaches. These topographic patterns directly inform the infrastructure-localized risk model proposed in this work, suggesting that geometric design elements define the locations where TP-associated behavioral degradation produces observable risk peaks.

\subsubsection{Infrastructure-Localized Risk Model}

The spatial distribution patterns revealed by DBSCAN clustering and 3D risk topography suggest that infrastructure geometry creates persistent, location-specific risk conditions that interact with behavioral factors to produce collision windows. While rider behavior remains an important factor—as evidenced by TP being the most influential behavioral feature in XGBoost (0.76)—our finding that 98.9\% of collision windows concentrate in just two spatial zones indicates that geometric design elements appear to create predictable risk locations where behavioral degradation consistently manifests.

The primary hotspot (Cluster 0) spans a specific lateral corridor between Y = 0.43 and 0.99 across nearly the entire longitudinal range, suggesting that roadway geometry—such as lane width, curvature, or intersection placement—creates consistent risk patterns. The secondary hotspot (Cluster 9) occupies a distinct lateral band between Y = 0.26 and 0.32, indicating a different geometric configuration with its own risk profile. This infrastructure-localized model complements rather than replaces behavioral safety approaches. It offers three practical insights. First, modifying geometric design elements in future hotspot designs may reduce collision risk, while operational measures are recommended for existing infrastructure, complementing behavioral interventions. Second, area-wide safety interventions may be less efficient than targeted, coordinate-specific infrastructure improvements. Third, the extreme spatial concentration provides a quantitative basis for prioritizing safety investments directly on the two primary hotspots, while behavioral interventions remain valuable for the remaining 1.1\% of risk.

Within the simulated environment, our findings suggest that infrastructure geometry may define the locations where TP-associated behavioral degradation produces risk. However, because the dominant 
hotspot corresponded to the designed four-way intersection, the observed concentration may partly reflect the predefined conflict 
density at that location rather than emerging solely from rider behavior. This integrated perspective indicates new directions for precision safety engineering, where interventions combine targeted infrastructure improvements with behavior-focused strategies.

\subsubsection{Two-Dimensional Spatial Heatmap of Riding Risk Distribution}

    \begin{figure}
    \centering
    \includegraphics[width=1\textwidth]{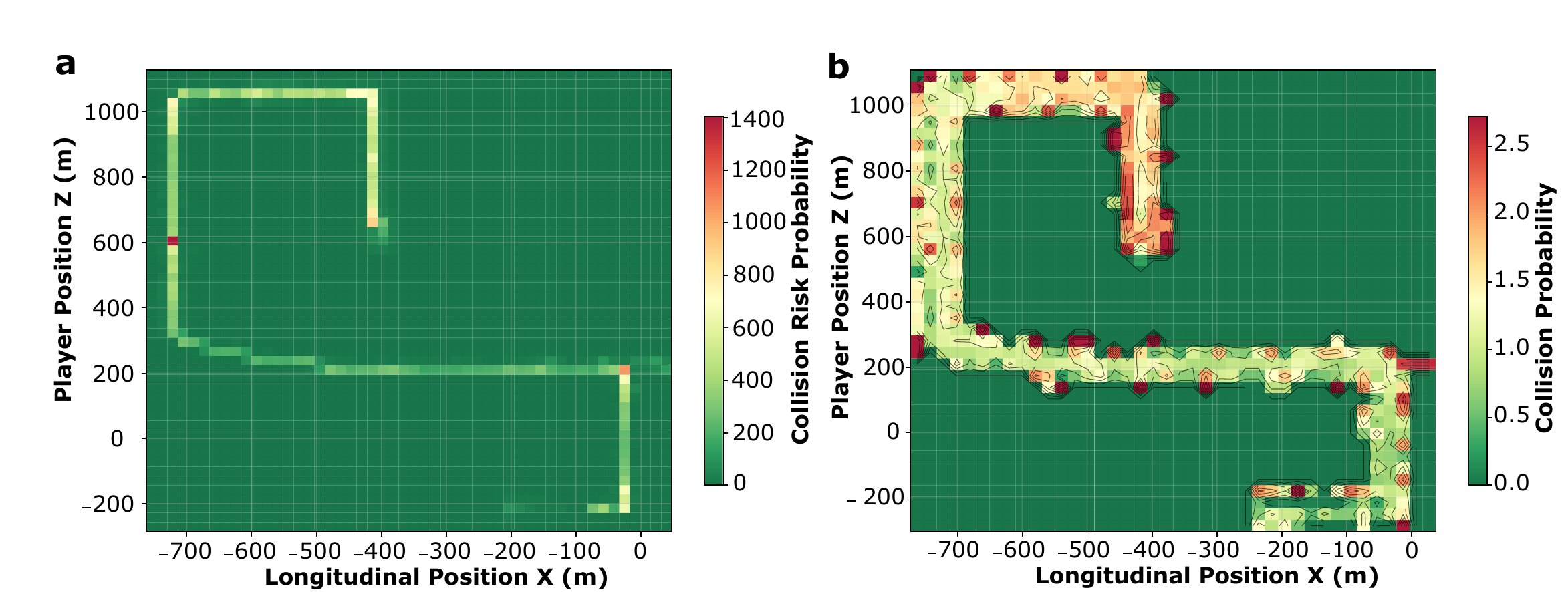}
    \caption{a. Two-dimensional spatial heatmap of riding risk distribution across the test environment. b. Enhanced Risk Heatmap with Probability Contours. Color intensity represents collision probability (red = high risk, green = low risk), with contour lines indicating probability levels. The heatmap indicates distinct spatial risk patterns and concentration zones.}
    \label{fig:spatial_heatmap}
    \end{figure}

The two-dimensional risk heatmap (Fig.~\ref{fig:spatial_heatmap}) is generated using a 2D histogram with 80×80 spatial bins, where color intensity represents the weighted count of collision windows. This provides a continuous visualization of collision probability across the simulated environment, complementing the discrete hotspot identification from DBSCAN clustering. Red zones indicate high probability, while green and blue zones indicate low to very low probability, with contour lines delineating risk gradients. Our analysis indicates extreme risk concentration. Most of the simulated environment appears in green and blue shades, indicating minimal risk. In stark contrast, two small areas appear in intense red, representing the primary and secondary hotspots. The primary hotspot appears as a dense red region spanning a wide longitudinal range but confined to a lateral corridor between Y = 0.43 and 0.99. The secondary hotspot appears as a smaller red region between Y = 0.26 and 0.32. The remaining areas show predominantly green and blue colors with widely spaced contour lines, suggesting localized concentration under the current simulator conditions. Together, the heatmap and DBSCAN results provide complementary visualization indicating that 99.9\% of collision windows occurred within identified hotspot regions in just 12 small areas, with two zones dominating at 98.9\%. 

\subsubsection{Exploratory Assessment of Hotspot Concentration}

To provide descriptive context for the observed spatial concentration of collision-associated windows (98.9\% within two hotspots), the observed distribution was compared with a simplified uniform reference distribution. Under this reference, collision-associated windows were assumed to be uniformly distributed across the 12 identified spatial clusters, resulting in an expected concentration of 16.7\% for two clusters. The uniform reference distribution was used solely as a descriptive benchmark to facilitate interpretation and does not represent an expected real-world collision distribution.

\begin{table}
\centering
\scriptsize
\caption{Exploratory comparison of observed hotspot concentration against a simplified uniform reference distribution.}
\label{tab:hotspot_significance}
\begin{tabular}{lll}
\toprule
\textbf{Metric} & \textbf{Value} & \textbf{Interpretation} \\
\midrule
Observed concentration in two hotspots & 98.9\% & Observed concentration of collision-associated windows \\
Reference concentration under uniform allocation & 16.7\% & Simplified descriptive benchmark (2 of 12 clusters) \\
\bottomrule
\end{tabular}
\end{table}

As summarized in Table~\ref{tab:hotspot_significance}, the observed concentration substantially exceeded this reference expectation. This comparison is intended as an exploratory descriptive assessment rather than formal inferential testing, because unequal spatial exposure, simulator-specific trajectories, and repeated collision-window observations may violate assumptions of independence. Therefore, these findings indicate substantial spatial concentration relative 
to the reference scenario and should not be regarded as evidence of causal infrastructure effects.

To provide descriptive context for differences across TP conditions, the proportion of collision windows within the primary hotspot was tabulated separately for NTP, LTP, and HTP (Table~\ref{tab:tp_hotspot_analysis}). The monotonic increase observed from 83.7\% to 94.8\% to 99.5\% is consistent with progressively greater spatial concentration under increasing TP conditions. However, formal inferential testing was not conducted because overlapping windows do not satisfy the assumption of independent observations.

\subsubsection{Sensitivity Analysis: Aggregated Collision Events}
\label{subsec:aggregation_sensitivity}

\begin{table}
\centering
\caption{Comparison of window-based and event-based hotspot concentration.}
\label{tab:aggregation_comparison}
\scriptsize
\begin{tabular}{lcc}
\toprule
\textbf{Metric} & \textbf{Window-Based} & \textbf{Event-Based} \\
\midrule
Primary hotspot concentration & 92.8\% & 96.5\% \\
Top two hotspots concentration & 98.9\% & 97.3\% \\
\bottomrule
\end{tabular}
\end{table}

To address the potential bias introduced by overlapping temporal windows, consecutive collision windows belonging to the same physical collision episode were aggregated into discrete collision events. Because 960~ms windows with 50\% overlap produce consecutive windows with an index difference of at most two, any sequence of collision windows separated by fewer than three index positions was treated as a single collision event. Spatial coordinates for each event were computed as the median position of all contributing windows.

DBSCAN clustering was repeated on the aggregated events using the same parameter configuration (eps = 0.3, min\_samples = 5). Table~\ref{tab:aggregation_comparison} summarizes the comparison between window-based and event-based analyses. Critically, the primary hotspot concentration was higher in the event-based analysis (96.5\%) than in the window-based analysis (92.8\%), confirming that the observed extreme spatial concentration is not an artifact of window segmentation. Both analyses converge on the same conclusion: collision-associated risk is highly localized within the simulated environment.

\subsubsection{Sensitivity Analysis: Temporal Window Size}
\label{subsec:window_sensitivity}

To assess whether the observed spatial concentration is robust to the choice of temporal window size, the DBSCAN analysis was repeated using spatial data derived from increasingly coarser temporal sampling. The 960~ms window with 50\% overlap was selected as the primary unit of analysis because it captures the temporal scale of collision-relevant behavioral events while maintaining sufficient sample size for spatial clustering. To evaluate robustness, the analysis was repeated using spatial observations corresponding to approximately 480~ms, 960~ms, and 1920~ms temporal scales.

Table~\ref{tab:window_sensitivity} summarizes the results. The primary hotspot concentration remained stable across temporal scales, ranging from 92.2\% to 92.8\%. The top two hotspots concentration also remained consistent, ranging from 98.3\% to 98.9\%. These results confirm that the observed extreme spatial concentration is robust to the selection of temporal window size.

\begin{table}
\centering
\caption{Sensitivity analysis: Effect of temporal window size on hotspot concentration.}
\label{tab:window_sensitivity}
\scriptsize
\begin{tabular}{lcc}
\toprule
\textbf{Window Size} & \textbf{Primary Hotspot} & \textbf{Top 2 Hotspots} \\
\midrule
480 ms & 92.8\% & 98.9\% \\
960 ms & 92.7\% & 98.7\% \\
1920 ms & 92.2\% & 98.3\% \\
\bottomrule
\end{tabular}
\end{table}

\subsubsection{TP-Stratified Spatial Risk Analysis}

\begin{figure}
\centering
\includegraphics[width=0.98\textwidth]{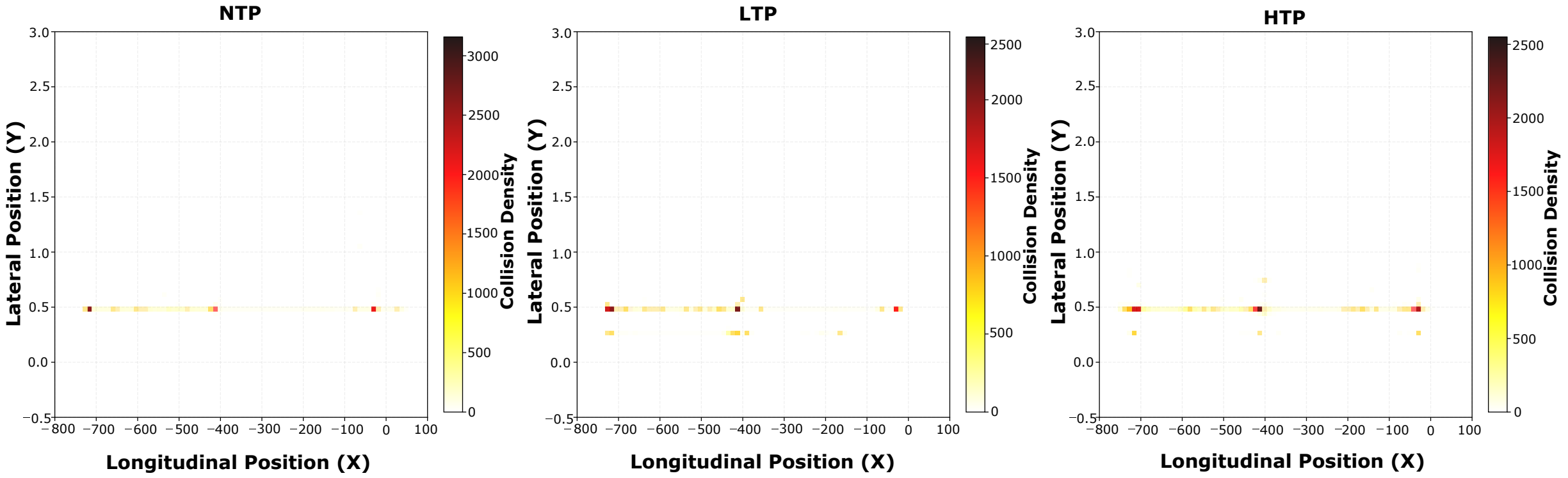}
\caption{Spatial risk distribution by TP condition. The hotspot location remains constant across NTP, LTP, and HTP, while collision density increases with TP severity (83.7\% → 94.8\% → 99.5\% in the primary hotspot).}
\label{fig:tp_heatmaps}
\end{figure}

To examine how cognitive stress modulates the spatial distribution of collision risk, we generated separate spatial heatmaps for NTP, LTP, and HTP conditions (Fig.~\ref{fig:tp_heatmaps}). The figure indicates that the hotspot location remains constant across all three conditions—centered on the primary hotspot (Cluster 0) corresponding to the main intersection. However, collision density within the hotspot varies systematically with TP severity.

\begin{table}
\centering
\scriptsize
\caption{Collision distribution across TP conditions in the primary hotspot 
(Cluster 0). \textit{Note: Values indicate the share of collision windows within the primary hotspot rather than separate physical collisions. Because 
of the 100 Hz sampling rate, 960 ms window duration, and 50\% overlap, one physical collision can appear across several windows.}}
\label{tab:tp_hotspot_analysis}
\begin{tabular}{lcc}
\toprule
\textbf{Condition} & \textbf{Percentage} & \textbf{Change from NTP} \\
\midrule
NTP (No Pressure)  & 83.7\% & — \\
LTP (Low Pressure)  & 94.8\% & +11.1\% \\
HTP (High Pressure)  & 99.5\% & +15.8\% \\
\bottomrule
\end{tabular}
\end{table}

Table~\ref{tab:tp_hotspot_analysis} quantifies this pattern. The share of collision windows occurring within the primary cluster (Cluster 0) rises from 83.7\% under NTP to 94.8\% under LTP to 99.5\% under HTP. These are shares of collision windows within the cluster, not collision rates per condition. Under higher TP conditions, collision windows increasingly fell within the primary cluster; the behavioral mechanism underlying this pattern warrants further investigation, though riders traveling at higher speeds have reduced reaction time at the main intersection \citep{pavlidis2016dissecting}.

Table~\ref{tab:cluster_summary} summarizes the spatial extents of the identified hotspots. The primary hotspot (Cluster 0) contains 92.8\% of all collision windows with a narrow lateral width (Y: 0.43-0.99) distributed across the longitudinal range X = -762.1 to 47.6. The secondary hotspot (Cluster 9) contains 6.1\% of collision windows with tighter lateral constraints (Y: 0.26-0.32). The remaining 10 clusters collectively contain just 1.1\% of collision windows, showing extreme spatial localization. For Clusters 0 and 9, detailed scenario features are provided in Table~\ref{tab:hotspot_mapping}.

\begin{table}
\centering
\caption{Summary of identified hotspot clusters with spatial extents}
\label{tab:cluster_summary}
\scriptsize
\begin{tabular}{lccc}
\toprule
\textbf{Cluster} & \textbf{Collision windows (\%)} & \textbf{X Range} & \textbf{Y Range} \\
\midrule
0 & 92.8\% & -762.1 to 47.6 & 0.43-0.99 \\
9 & 6.1\% & -722.9 to -23.6 & 0.26-0.32 \\
2 & 0.47\% & -410 to -397 & 0.65-0.75 \\
11 & 0.23\% & -720 to -695 & 0.6-0.8 \\
5 & 0.10\% & -65 to -55 & 1.0-1.2 \\
Others (7 clusters) & 0.16\% & Various & Various \\
\bottomrule
\end{tabular}
\end{table}

Additional behavioral findings reinforce this TP-related increase in risk. The NTP condition showed an average speed of 26.5 km/h (SD = 15.9), which rose 
to 36.0 km/h (SD = 20.9) under LTP and further to 43.1 km/h (SD = 26.2) under HTP (Table~\ref{tab:speed_by_tp}). This suggests that greater cognitive stress is linked with faster riding and higher speed variability. Compared with NTP, HTP exhibited a 62.9\% elevation in average speed and a 65\% rise in speed variability (SD grew from 15.9 to 26.2). This behavioral escalation provides a mechanistic account of why collision concentration at the intersection intensifies under higher stress: riders traveling faster have reduced reaction time and increased stopping distance at the same geometric location, making intersection-related collision windows progressively more likely.

\begin{table}
\centering
\scriptsize
\caption{Mean riding speed and standard deviation by TP condition}
\label{tab:speed_by_tp}
\begin{tabular}{lccc}
\toprule
\textbf{Condition} & \textbf{Mean Speed (km/h)} & \textbf{SD (km/h)} & \textbf{Change from NTP} \\
\midrule
NTP (No Pressure) & 26.5 & 15.9 & — \\
LTP (Low Pressure) & 36.0 & 20.9 & +35.8\% \\
HTP (High Pressure) & 43.1 & 26.2 & +62.9\% \\
\bottomrule
\end{tabular}
\end{table}

This finding provides visual and quantitative evidence for the integrated model proposed in this work: infrastructure geometry defines where risk is highest (the intersection), while TP determines the degree of risk concentration. Under high stress (HTP), risk becomes almost exclusively localized to the intersection (99.5\%), supporting the claim that TP-associated behavioral degradation interacts with specific infrastructure geometries to produce extreme spatial risk concentration.

\subsubsection{Practical Applications and Intervention Efficiency}

The extreme spatial concentration of collision windows suggests potential opportunities for targeted safety interventions. Within the simulated environment, resource allocation focused on identified 
hotspots captured locations containing 99.9\% of observed collision windows. However, these findings should be considered hypothesis-generating 
rather than prescriptive, as the controlled environment may overestimate spatial concentration relative to real-world conditions. For urban planners and transportation agencies, this finding has direct practical implications. Instead of investing in generalized safety measures across wide areas, resources can be directed precisely to the coordinate locations where risk is concentrated. The primary hotspot (Cluster 0, containing 92.8\% of collision windows) indicates potential for targeted operational safety measures such as enhanced signage, dynamic speed warning systems, signal timing adjustments, or sensor-based rider alert systems, rather than costly and often infeasible geometric redesign of existing infrastructure. The secondary hotspot (Cluster 9, containing 6.1\% of collision windows) represents the next priority for intervention.

This precision approach offers three key advantages over conventional methods. First, it offers potential for risk reduction per unit investment, subject to future validation by focusing on areas with highest collision density. Second, it minimizes disruption by limiting construction or modifications to small, well-defined zones. Third, it enables rapid evaluation of intervention effectiveness since changes are confined to specific coordinates. Overall, our findings support a shift from area-wide safety campaigns to coordinate-specific infrastructure planning, offering an effective, evidence-based strategy for urban PTW safety improvement.

\subsection{Feature Contribution Analysis}
\label{sec:feature_contribution}

To complement the spatial clustering findings, we employed XGBoost to quantify feature contributions and identify key risk factors. This analysis indicates the relative predictive importance of behavioral versus spatial factors, showing that TP is the most influential feature associated with collision occurrence, while spatial coordinates identify where these behavioral risks manifest.

\subsubsection{Predictive Performance Validation}

Before analyzing feature importance, we first assessed the XGBoost model's predictive performance to verify that the importance estimates originated from a model with sufficient predictive strength. As shown in Table~\ref{tab:xgboost_performance}, the model achieved discriminative performance (ROC-AUC = 0.983, F1-score = 0.909), correctly identifying 93.3\% of collision windows (recall) with 88.7\% precision. These results indicate that the feature importance estimates presented below are based on a model that captures meaningful collision risk signals.

\begin{table}
\centering
\renewcommand{\arraystretch}{1.5}
\scriptsize
\caption{XGBoost classification performance for collision window prediction}
\label{tab:xgboost_performance}
\begin{tabular}{lccccc}
\hline
\textbf{Metric} & \textbf{ROC-AUC} & \textbf{F1-score} & \textbf{Precision} & \textbf{Recall} & \textbf{Accuracy} \\
\hline
Value & 0.9830 & 0.9093 & 0.8865 & 0.9333 & 0.9255 \\
\hline
\end{tabular}
\end{table}

The high ROC-AUC (0.983) reflects that spatial coordinates (X, Y) are included as features, and collision windows exhibit extreme spatial concentration (92.8\% in a single hotspot). The model achieves high discrimination primarily by learning that spatial location within the primary hotspot is associated with collision occurrence. This is not data leakage—spatial position is a legitimate predictor of where collisions occur—but rather a quantitative indication of our central finding: collision risk is concentrated in specific spatial coordinates. 

Crucially, to assess whether TP remains important beyond its correlation with spatial location, we performed a subgroup analysis: Within the primary hotspot (Cluster 0), TP maintained high feature importance (0.71), while outside the hotspot, TP importance increased to 0.82. This indicates that TP predicts collision risk independent of spatial location and becomes particularly influential in low-risk areas where cognitive stress may trigger otherwise avoidable collisions. This subgroup analysis supports the integrated model where infrastructure defines where risk is highest, but TP determines risk escalation patterns.

The subgroup analysis was performed using the identical XGBoost hyperparameters and 5-fold stratified cross-validation, with separate models trained on collision windows falling within Cluster 0 (primary hotspot) versus all other non-noise clusters. The primary purpose of this analysis remains feature importance ranking to identify behavioral and kinematic predictors of collision risk, not to develop a deployment-ready prediction system.

\subsubsection{Feature Importance Ranking}

\begin{figure}
\centering
\includegraphics[width=0.85\textwidth]{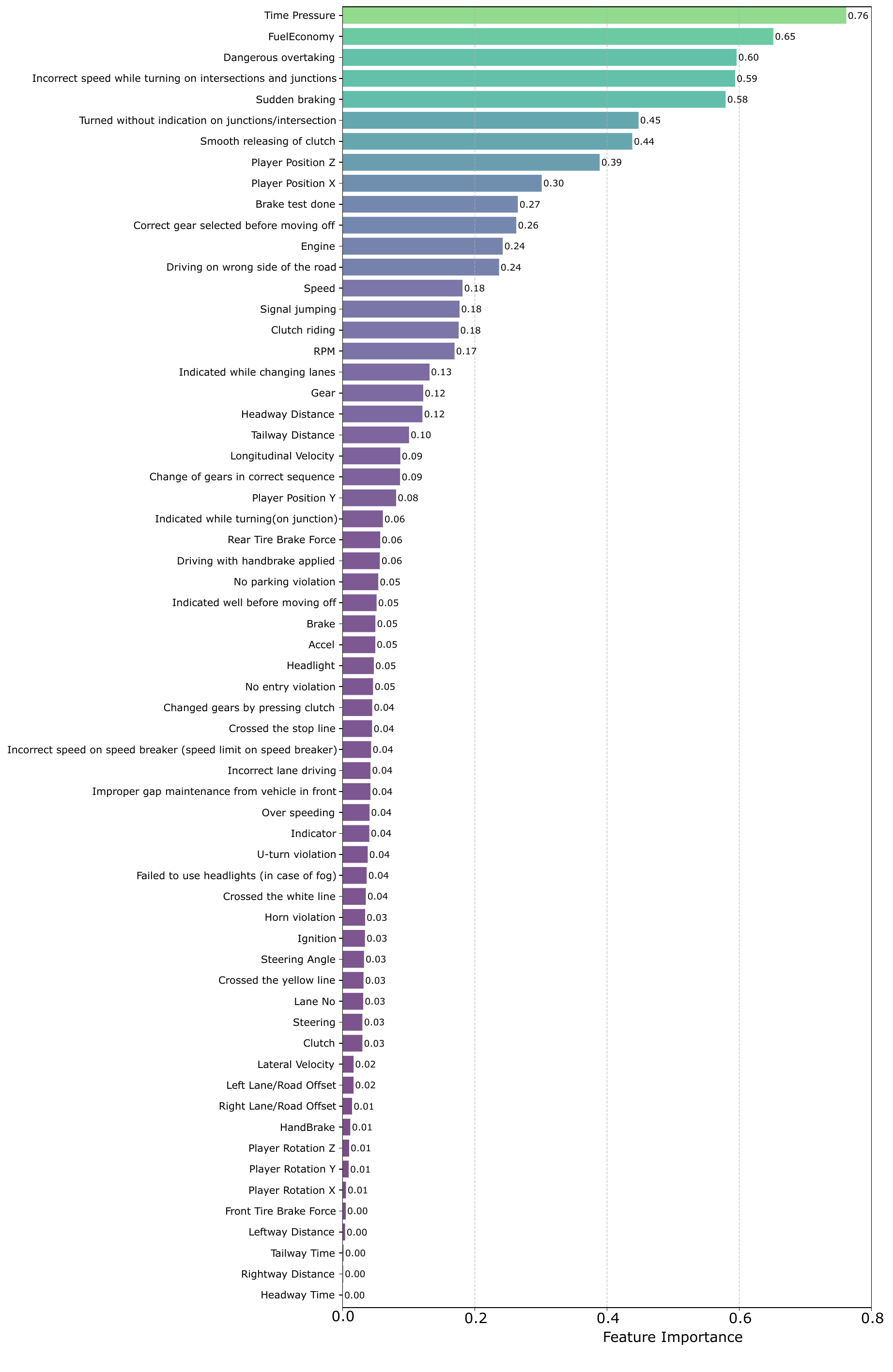}
\caption{Gain-based feature importance from XGBoost. TP ranks as the most influential feature, followed by behavioral violations, while spatial coordinates (X, Y) identify collision locations.}
\label{fig:feature_importance}
\end{figure}

Fig.~\ref{fig:feature_importance} presents the gain-based feature importance rankings from XGBoost. TP ranks as the most influential behavioral feature with an importance score of 0.76, followed by Dangerous Overtaking (0.60), and Incorrect Speed at Intersections (0.59). Spatial coordinates showed moderate importance (X = 0.30, Y = 0.06), consistent with the geographic localization of risk identified through DBSCAN clustering.

\subsubsection{Feature Correlation Analysis}

\begin{figure}[!t]
\centering
\includegraphics[width=0.98\textwidth]{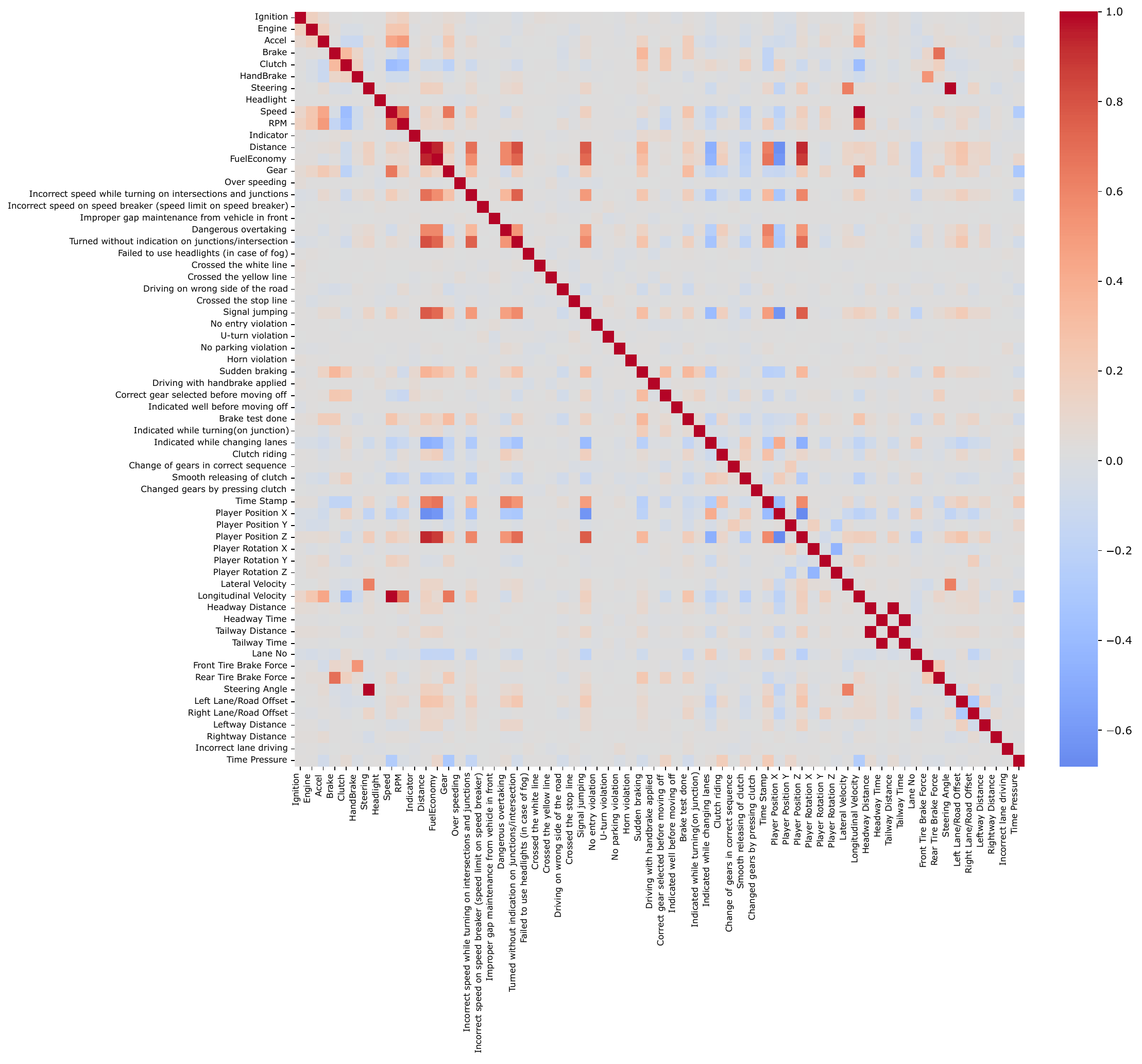}
\caption{Heatmap of correlations between input features. Positive correlations 
appear in red, while negative correlations appear in blue. Strength thresholds: 
weak (\(|r| < 0.3\)), moderate (\(0.3 \le |r| < 0.5\)), and strong 
(\(|r| \ge 0.5\)).}
\label{fig:CorrelationAnalysis}
\end{figure}

Fig.~\ref{fig:CorrelationAnalysis} presents the correlation heatmap that examines pairwise relationships among spatial and kinematic features. The TP condition shows a moderate positive Spearman correlation with speed variance ($\rho = 0.42$), indicating that higher cognitive stress tends to co-occur with increased speed variability. In contrast, TP exhibits a moderate negative Spearman correlation with headway maintenance (\(r = -0.38\)), suggesting that riders under TP tend to maintain shorter following distances.

These correlation patterns are consistent with the behavioral escalation observed in the TP-stratified analysis. The positive association between TP and speed variability aligns with the progressive increase in mean speed from 26.5 km/h under NTP to 43.1 km/h under HTP. Similarly, the negative association between TP and distance maintenance is consistent with reduced safety margins under TP, which may contribute to the increasing collision concentration at the main intersection (from 83.7\% under NTP to 99.5\% under HTP). Among other notable correlations, dangerous overtaking shows a moderate positive correlation with incorrect speed at intersections (\(r = 0.51\)), suggesting that these risky behaviors tend to occur together. Speed variance and acceleration variance are correlated (\(r = 0.67\)), reflecting the inherent relationship between speed fluctuations and acceleration patterns. Spatial coordinates (X, Y) show weak correlations with behavioral features, supporting the interpretation that spatial location and behavioral risk factors capture largely independent dimensions of collision risk.

These associations provide supporting evidence for the integrated model proposed in this work, where TP-associated behavioral degradation (increased speed variability, reduced headway) interacts with specific infrastructure geometries to produce extreme spatial risk concentration.

\subsubsection{Integrated Risk Model}

The DBSCAN clustering and XGBoost analyses reveal complementary findings. DBSCAN shows that 98.9\% of collision windows concentrate in two spatial hotspots, identifying where infrastructure geometry creates persistent risk conditions. XGBoost indicates that TP (0.76) is the most influential behavioral feature associated with collision occurrence, followed by behavioral violations (Dangerous Overtaking = 0.60). This indicates that cognitive stress (TP) is a key behavioral factor associated with collision risk. Together, these findings suggest an integrated model: TP-associated behavioral degradation interacts with specific infrastructure geometries to produce extreme spatial risk concentration. Infrastructure geometry defines the location of risk; TP defines the magnitude.

\subsubsection{Mediation Analysis: TP, Speed, and Collision Risk}
\label{subsec:mediation_analysis}

To disentangle the direct effect of TP on collision risk from its indirect effect through speed, a series of logistic regression models were estimated. Model 1 included TP as the sole predictor of collision occurrence. Model 2 added speed as a covariate to assess whether TP remains associated with collision risk after controlling for its effect on riding speed.

Table~\ref{tab:mediation_models} summarizes the results. In Model 1, TP was significantly associated with collision risk ($\beta = -0.054$, $OR = 0.948$, $p < 0.001$). In Model 2, TP continued to show high significance after speed was included 
($\beta = -0.195$, $OR = 0.823$, $p < 0.001$), and speed demonstrated a 
significant independent effect as well ($\beta = -0.018$, $OR = 0.982$, 
$p < 0.001$). Since TP is coded with 0 = HTP, 1 = LTP, and 2 = NTP, the negative coefficients imply that higher TP codes (corresponding to lower time 
pressure) are linked to reduced collision risk. The model fit improved substantially when speed was added, as indicated by the AIC decrease from 173,644 (Model 1) to 168,668 (Model 2) and the pseudo-$R^2$ increase from 0.0004 to 0.0290.

TP remained statistically significant after controlling for speed, 
suggesting that cognitive stress relates to collision risk through both direct 
and speed-mediated pathways. The direct effect of TP on collision risk cannot be fully explained by speed alone. This finding supports the interpretation that cognitive stress contributes to collision risk through multiple behavioral pathways, including but not limited to elevated speed.

\begin{table}
\centering
\caption{Logistic regression models predicting collision occurrence.}
\label{tab:mediation_models}
\scriptsize
\begin{tabular}{lcccccc}
\toprule
\textbf{Model} & \textbf{Predictors} & \textbf{$\beta$} & \textbf{OR} & \textbf{p-value} & \textbf{AIC} & \textbf{Pseudo-$R^2$} \\
\midrule
Model 1 (TP only) & Time Pressure only & -0.054 & 0.948 & $< 0.001$ & 173,644 & 0.0004 \\
\midrule
\multirow{2}{*}{Model 2 (TP + Speed)} & Time Pressure & -0.195 & 0.823 & $< 0.001$ & \multirow{2}{*}{168,668} & \multirow{2}{*}{0.0290} \\
                          & Speed & -0.018 & 0.982 & $< 0.001$ & & \\
\bottomrule
\end{tabular}
\end{table}

\subsection{Implications for Safety Practice and Management}

The spatial concentration findings carry direct implications for safety practitioners and managers. Because cognitive stress does not degrade rider performance uniformly but concentrates risk at specific geometric locations, safety interventions can be prioritized where stress-induced risk actually materializes—rather than spread thinly across an entire network. The spatial analysis indicates that within the simulator environment, 12 hotspots contained 99.9\% of observed collision windows, with a single primary hotspot containing 92.8\% of windows. Within the simulated environment, this extreme spatial concentration indicates that precision, coordinate-specific infrastructure interventions could potentially complement area-wide safety investments. However, these findings should be considered hypothesis-generating rather than prescriptive, as the controlled environment may overestimate spatial concentration relative to real-world conditions.

For existing roadways, where geometric redesign is not feasible, operational safety measures may warrant further evaluation at the identified hotspots. These include enhanced signage, dynamic speed warning systems, signal timing adjustments, sensor-based monitoring, and targeted enforcement. The high concentration of risk may enable targeted deployment of these measures focused exclusively on the 12 identified hotspots rather than area-wide coverage, reducing the geographic scope of intervention while addressing 99.9\% of observed collision windows. TP-stratified analysis indicates that under high stress conditions (HTP), 99.5\% of collision windows concentrate at the primary intersection (Cluster 0)—up from 83.7\% under NTP—suggesting that operational interventions at this location should be prioritized during time-sensitive travel periods. For future road designs, geometric considerations such as lane width and sight lines should inform intersection configuration to mitigate collision risk under cognitively demanding conditions.

While this framework offers potential for targeted interventions, implementation challenges include funding constraints, stakeholder coordination, and the need for regulatory changes. Future research should assess the cost-effectiveness and feasibility of implementing such coordinate-specific interventions in diverse urban contexts.

These findings suggest that effective safety interventions must address both dimensions: (i) incorporating hotspot-aware geometric design principles in future road infrastructure, and (ii) deploying operational safety measures on existing roadways. The integrated model—where TP-associated behavioral degradation interacts with specific infrastructure geometries—provides a more complete framework for understanding PTW collision risk than either perspective alone. This dual approach aligns with the Safe System Approach, where the road system must be designed to accommodate human error while also managing behavioral risk factors through targeted interventions.

\section{Conclusion}
\label{sec:conclusion}

This study analyzed 129,209 labeled multivariate time-series sequences from a high-fidelity PTW simulator to uncover spatial patterns of collision risk and identify spatial patterns consistent with an infrastructure-localized risk interpretation. Using DBSCAN clustering, we identified 12 distinct clusters, with two dominant clusters accounting for 98.9\% of all collision windows. Cluster 0, the primary hotspot, contained 92.8\% of incidents, while Cluster 9 contained an additional 6.1\%—representing a substantially higher spatial risk concentration than reported in prior hotspot studies, where hotspots collectively cover 6--8\% of the road network and contain approximately 50\% of crashes \citep{bil2019spatiotemporal}. The remaining 10 zones collectively accounted for only 1.1\% of collision windows, indicating extreme spatial localization.

XGBoost feature importance analysis indicates that TP (0.76) is the most influential behavioral feature of collision occurrence, followed by dangerous overtaking (0.60) and incorrect speed at intersections (0.59). The TP-stratified analysis further shows that this spatial concentration intensifies with cognitive stress—from 83.7\% under NTP to 99.5\% under HTP—while the hotspot location remains constant. Together, these findings support an integrated model in which TP-associated behavioral degradation (increased speed, reduced headway) interacts with specific infrastructure geometries to produce extreme spatial risk concentration.

The clustering results suggest potential opportunities for targeted investigation, subject to field validation. Within the simulated environment, identified hotspots captured 99.9\% of observed collision windows. These findings should be considered as a potential hotspot prioritization framework requiring further 
field validation rather than direct evidence for urban infrastructure modification. The concentration observed at the primary hotspot partially reflects the 
designed conflict density at the main intersection, and future work should 
evaluate the framework using varied road configurations with differing 
conflict patterns. The primary hotspot can motivate future targeted investigation such as lane geometry redesign, enhanced signage, or sensor deployment. The infrastructure-localized risk model introduced in this work offers a potential replicable, data-driven framework for urban safety planning that may offer risk reduction per unit investment while minimizing disruption through targeted, small-zone interventions. Subject to real-world validation, this framework could be operationalized by transportation agencies through spatial clustering of incident data to identify hotspots, combined with TP-sensitive behavioral profiling to guide targeted infrastructure-behavioral interventions.

These findings are consistent with the Safe System Approach, which stresses that road infrastructure should be designed to tolerate human error. This principle is operationalized here by concentrating infrastructure investment at identified hotspots where PTW collision risk is most extreme, particularly under cognitive stress conditions.

\section{Discussion}
\label{sec:discussion}

The findings of this study should be interpreted within the context of the simulated environment in which they were obtained. The 4.8~km 
urban route was designed to include a range of conflict points, including a four-way signalized intersection with a dedicated right-turn 
lane, pedestrian crossings, a speed breaker, and a lane merge point. The dominant hotspot identified through DBSCAN clustering corresponded 
to the main four-way intersection, which also represented the highest conflict density location in the designed scenario.

This alignment raises an important consideration: the observed spatial concentration may partly reflect the predefined conflict density at the intersection rather than emerging solely from rider behavior. In other words, the high concentration of collision windows at the primary hotspot is consistent with, but not independent of, the experimental design. The findings should therefore be interpreted as demonstrating the utility of the proposed hotspot identification 
framework rather than as direct evidence that urban intersections inherently generate extreme collision concentration. Importantly, while the concentration magnitude may be influenced by the designed conflict density, the framework successfully identified 
where collision-associated risk concentrated, demonstrating its utility for hotspot detection even when applied to a pre-defined scenario.

Future studies should replicate this analysis across multiple road layouts with different conflict distributions to determine whether similar concentration patterns emerge when conflict density is not concentrated at a single location. Such validation would strengthen the generalizability of the proposed behavioral–spatial risk framework 
and clarify the extent to which the observed patterns reflect infrastructure geometry versus experimental design.

    \section{Research Contribution}
    \label{sec:contribution}
       
   The main contributions of this work are as follows:

\begin{enumerate}
    \item Using DBSCAN clustering, we show that 98.9\% of all PTW collision risk concentrates in just two spatial hotspots, with a single primary hotspot accounting for 92.8\% of observed collision windows—indicating extreme spatial localization of PTW collision risk.

    \item We demonstrate that collision concentration at the primary hotspot rises monotonically with cognitive stress, from 83.7\% under no time pressure (NTP) to 94.8\% under low time pressure (LTP) to 99.5\% under high time pressure (HTP), while the hotspot location itself remains fixed at the same intersection.

    \item Feature importance analysis identifies TP as the most influential behavioral feature associated with collision occurrence (importance = 0.76), ahead of dangerous overtaking (0.60) and incorrect speed at intersections (0.59), suggesting that cognitive stress is the dominant behavioral driver of risk.

    \item We integrate DBSCAN clustering, 2D histogram-based risk heatmaps, cubic-interpolated 3D risk topography, and XGBoost-based feature importance into a single replicable framework for coordinate-specific urban safety planning, supporting targeted infrastructure prioritization at the 12 identified hotspots, which together capture 99.9\% of observed collision windows.
\end{enumerate}

\section{Limitations and Future Work}
\label{sec:limitations}

Although this study offers insights into the behavioral and spatial patterns 
of collision-related risk in a controlled simulator setting, several 
limitations warrant consideration.

This research was carried out on a validated PTW simulator, which provided a controlled and repeatable environment for examining rider behavior under different TP conditions. Nevertheless, simulator-based behavior may not fully represent real-world riding, where traffic interactions, environmental variability, and the consequences of actual crashes are more complex. Consequently, the identified hotspot patterns should be interpreted within the simulated environment, and future studies should validate their generalizability using naturalistic riding data and field observations.

The participant sample consisted solely of male riders (51 individuals). 
This reflects Indian crash data showing that male riders accounted for approximately 85--87\% of PTW fatalities from 2019 to 
2023~\citep{morth2019,morth2023}, and that women hold only around 6\% of motor vehicle licenses~\citep{GUPTA2026108408,tripcentre2023roadsafety,
atif2026modeling}. Nevertheless, the results may not extend to female riders, 
a concern that is increasingly relevant as female PTW ridership rises worldwide. Future studies should examine riding behavior across genders and 
assess whether the spatial concentration patterns observed here hold for different rider groups.

The spatial analysis was conducted using a single urban simulator scenario. Future studies should examine a broader range of roadway geometries, traffic environments, and operational conditions to determine whether similar hotspot concentration patterns are consistently observed.

This study examined the influence of TP independently. Future work should investigate how TP interacts with other factors, including rider fatigue, distraction, adverse weather, and varying traffic density, to better understand their combined effects on riding behavior and the spatial concentration of collision-associated risk.

The findings are conditional on the single simulated urban route used in this study. Because the dominant hotspot corresponded to the designed four-way intersection, which also had the highest 
conflict density, the observed concentration may partly reflect the experimental design rather than emerging solely from rider behavior. Additionally, the findings represent collision-associated behaviors in a simulator environment rather than direct estimates 
of real-world crash distributions. Future studies should replicate this analysis across multiple road layouts with different conflict distributions and validate the framework using naturalistic riding 
data before operational implementation.



\section*{CRediT authorship contribution statement}

\textbf{Sumit Satishrao Shevtekar:} Conceptualization, Formal analysis, Investigation, Methodology, Software, Writing – original draft, Writing – review \& editing, Data curation, Validation, Visualization. \textbf{Chandresh Kumar Maurya:} Conceptualization, Formal analysis, Funding acquisition, Investigation, Methodology, Project administration, Resources, Supervision, Validation, Writing – review \& editing. \textbf{Gourab Sil:} Conceptualization, Formal analysis, Funding acquisition, Investigation, Methodology, Project administration, Resources, Supervision, Validation, Writing – review \& editing. \textbf{Subasish Das:} Formal analysis, Supervision, Validation, Writing – review \& editing.

\section*{Funding}
This work was supported by the IIT Indore Young Faculty Research Catalyzing Grant (YFRCG) Scheme [Project ID: IITI/YFRCG/2023-24/01].

\section*{Acknowledgments}
The authors wish to thank all volunteers who participated in this study. 
We also acknowledge Manvendra T. for his valuable help with data collection.

\section*{Data Availability}
The datasets and code supporting this study can be obtained from the corresponding author upon reasonable request following publication.

\section*{Declaration of Competing Interest} 

The authors declare no conflict of interest.



 \bibliographystyle{elsarticle-harv} 

 \bibliography{cas-refs}



\end{document}